\documentclass{article} 
\usepackage{iclr2027_conference,times}
\usepackage{algorithm}
\usepackage{algpseudocode}
\usepackage{makecell}

\usepackage{amsmath}
\usepackage{amssymb}
\usepackage{amsfonts}
\usepackage{bm}
\usepackage{mathtools}
\usepackage{todonotes}
\usepackage{amsmath,amssymb,booktabs,tabularx} 
\usepackage{algorithm}
\usepackage{algpseudocode}
\usepackage{placeins}

\usepackage{amsmath,amsfonts,bm}

\def\eqref#1{equation~\ref{#1}}

\def\1{\bm{1}}

\DeclareMathAlphabet{\mathsfit}{\encodingdefault}{\sfdefault}{m}{sl}
\SetMathAlphabet{\mathsfit}{bold}{\encodingdefault}{\sfdefault}{bx}{n}

\newcommand{\morphsup}{\mathrm{M}}
\newcommand{\policysup}{\mathrm{\Pi}}

\definecolor{nicepurple}{RGB}{148,0,211}

\usepackage{url}
\usepackage{graphicx}

\usepackage[colorlinks = true,
            linkcolor = black,
            urlcolor  = blue,
            citecolor = teal,
            anchorcolor = blue]{hyperref}

\usepackage{enumitem}

\usepackage{wrapfig,bm,amsmath}  

\title{Differentiable evolution of agile agents}

\author{%
Yuchen Cao and Sam Kriegman
\\Northwestern University
}

\usepackage{xcolor}
\definecolor{editcolor}{RGB}{205, 85, 0}

\iclrfinalcopy 
\begin{document}

\maketitle

\begin{figure}[htbp]
    \centering
    \includegraphics[width=\textwidth]{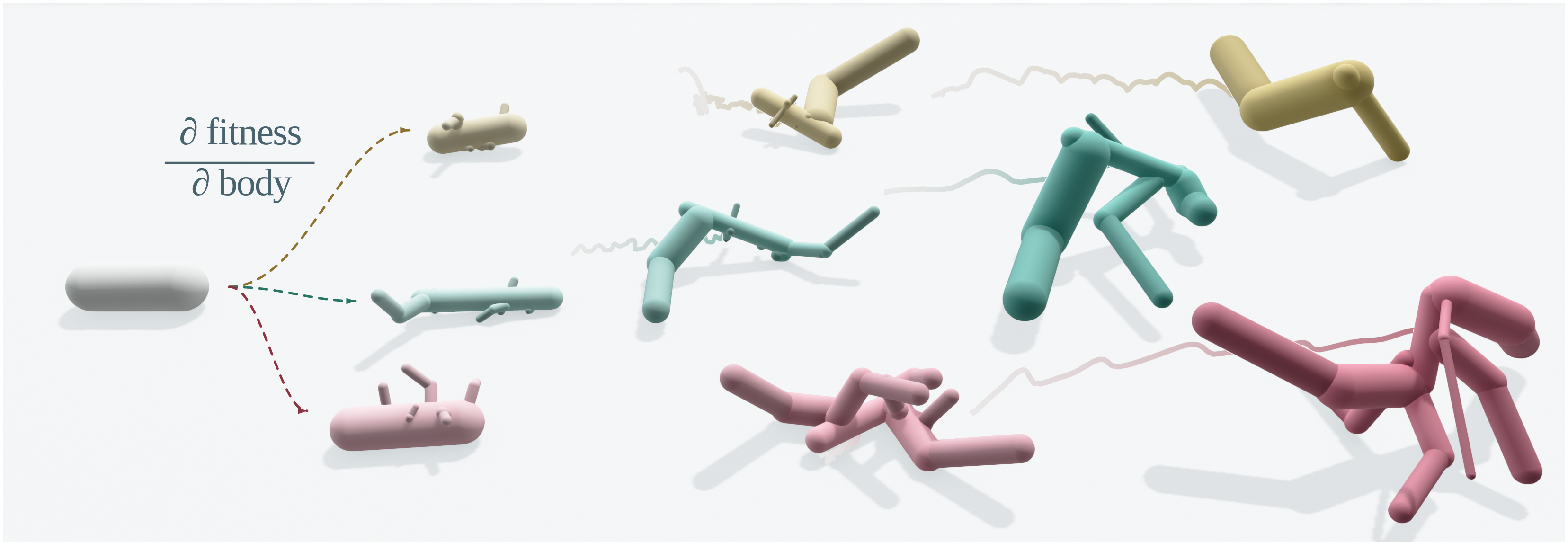}
    \caption{Articulated rigid-bodied robots evolve from a common ancestor (gray link, \textit{left}) into distinct species (\textit{right})  following the gradient of fitness with respect to the robot's body plan. Videos can be found on our \href{https://anonymous.4open.science/w/supple-mat-33-8f7696245-C7FD}{project page}.}
    \label{fig:teaser}
\end{figure}

\begin{abstract}

It is usually much easier 
to compute meaningful policy gradients than meaningful design gradients,
especially in jointed rigid bodies that move quickly and gracefully 
on land.
Whereas soft bodies without bones and joints naturally lend themselves to continuous modeling, they are generally slower, weaker, and less interesting in terrestrial environments.
Here we demonstrate end-to-end differentiable evolution of
articulated agents capable of agile legged locomotion.
Starting from a primordial capsule, 
jointed links emerge and grow and move along the body as others shrink and disappear,
across evolutionary time,
depending on derivatives of fitness with respect to design variables.
These variables were sampled from a distribution to produce a population of designs, which were controlled by a shared universal policy.
Gradients were averaged across 
individuals in the population 
and
across truncated learning windows
inside each forward simulation
to update the design distribution 
and universal controller concurrently.
This enables the sample-efficient discovery and gradient-based optimization of novel robots with exciting athletic behaviors.


%


\end{abstract}

\section{Introduction}
\label{sec:intro}

Learning and evolution can be seen as formally equivalent 
processes of 
incremental adaptation 
operating on different timescales
\citep{pigliucci2008evolvability,friston2010free,watson2016can}.
The essential difference is that while
learning occurs within a given species,
evolution transmutates one species into another.
Thus, fins become limbs and feet become hands with which increasingly sophisticated behaviors can be learned.
In robots, evolution and learning are usually conducted in simulation \citep{lipson2000automatic,yu2026reconfigurable,guo2026evolving}
and under certain conditions,
gradients of behavior can be computed with respect to the robot's physical layout \citep{matthews2023efficient}.

To date however, the conditions that enabled differentiable evolution have required robots to be entirely soft, jointless, volumetrically actuated bodies 
\citep{ma2021diffaqua,matthews2023efficient,cochevelou2023differentiable,kobayashi2024computational}.
This allowed every part of a robot's body to continuously increase and decrease in physicality (mass, elasticity) and actuation amplitude, while also
smoothing the robot's dynamics such that useful design gradients could be backpropagated across long periods of time. 
But these simplifying assumptions
inhibited the robot's movement on land.
In the extreme case,
gradient computation required the robot
to be suspended in a fluid  \citep{ma2021diffaqua}.
Although some exhibited terrestrial locomotion \citep{matthews2023efficient,cochevelou2023differentiable,kobayashi2024computational}, they were in many ways 
like a fish out of water, bouncing awkwardly along the surface.
Some gradient-based approaches have been reported for optimizing the orientation or length of a 
rigid bodied robot's limbs \citep{ha2017joint,spielberg2017functional} 
but the robot lacked agility and its overall structure was presupposed and held fixed---new species could not emerge.
Similarly,
\cite{Xu-RSS-21} optimized the geometry of links within an immotile serial chain manipulator 
using gradient information from differentiable simulation. 
\cite{strgar2024evolution}
used simulation gradients to learn graceful locomotion in evolving robots, but evolution itself was not differentiable: mutations randomly added and removed body parts.
Simulation gradients 
have also been used to accelerate policy learning but not morphological evolution in agile 
articulated agents \citep{xu2022accelerated,georgiev2024adaptive,xing2024stabilizing}.

Without access to first-order analytic gradients of fitness with respect to morphology, the utility of potential design changes must be estimated from sampled task returns. 
\cite{schaff2019jointly} did so by optimizing a distribution over continuous design parameters 
using a score-function estimator, 
while \cite{yuan2022transformact} modeled morphological transformations as actions to be learned jointly with control policies.
\cite{lu2025bodygen} identified unbalanced reward signals between the design and control stages as a source of optimization inefficiency and introduced temporal credit assignment to rebalance this zeroth-order formulation.

\begin{figure}[!t]
    \centering
    \includegraphics[width=\textwidth]{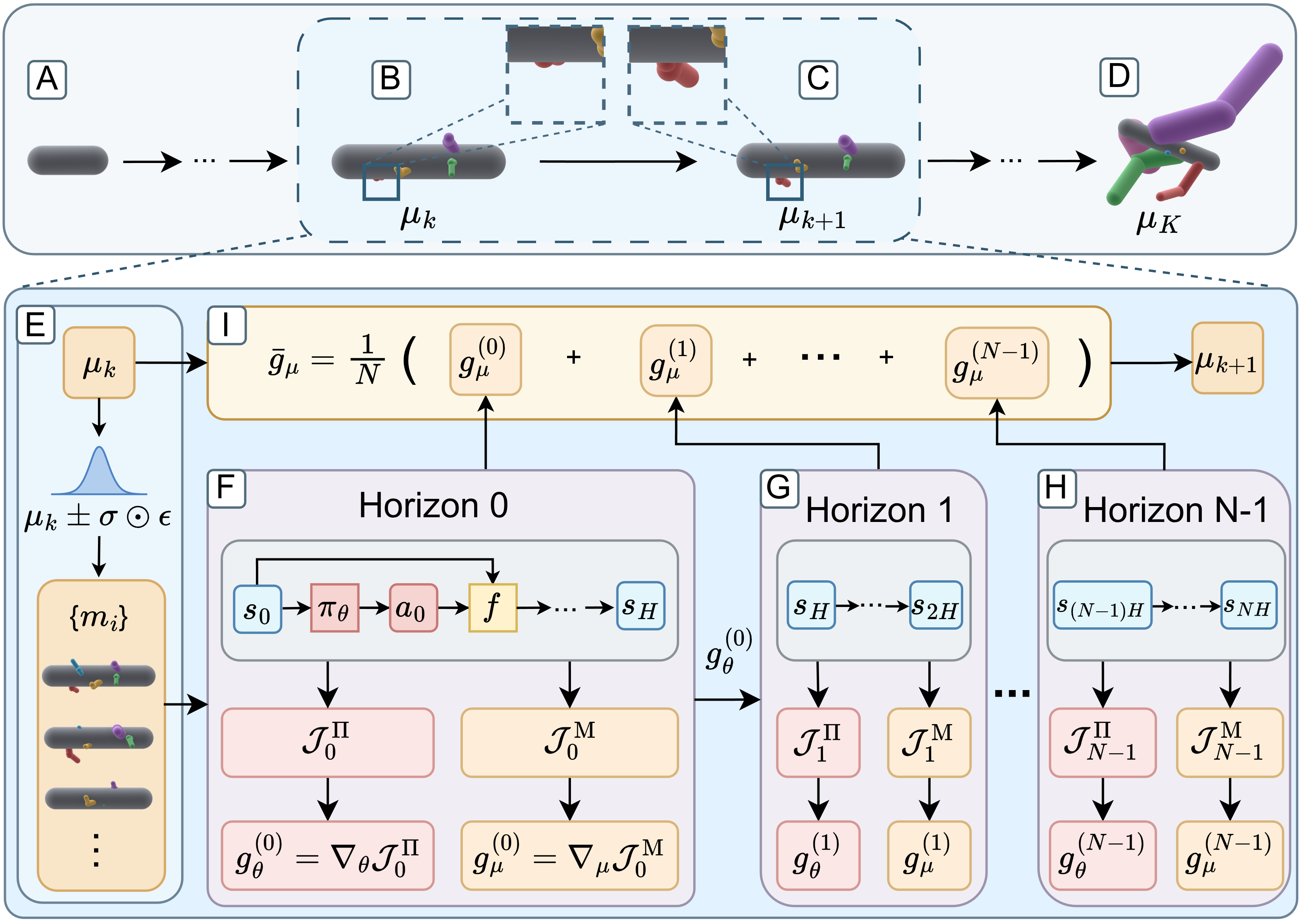}
    \caption{\textbf{Differentiable co-design of kinematic structure and neural control.}
    Robots begin as an immotile link (\textbf{A}) 
    and pass through intermediate forms (\textbf{B} and \textbf{C}) 
    as they evolve into a final, optimized morphology (\textbf{D}).
    In each generation of evolution,
    a population of robots is generated with morphologies sampled from a distribution centered about $\mu_k$ (\textbf{E}).
    The robots behave across $N$ short-horizon chunks of simulation (\textbf{F--H}) using a shared, morphology-conditioned universal controller.
    Policy gradients are applied between consecutive horizons while
    morphology gradients are accumulated across horizons (\textbf{I}) and used to update the distribution from $\mu_k$ to $\mu_{k+1}$.}
    \label{fig:core_algorithm}
\end{figure}

Here we introduce the differentiable evolution of articulated robots capable of moving quickly across terrestrial environments (Fig.~\ref{fig:teaser}). 
We present \textbf{FORM} 
(First-Order Robot Morphogenesis; Fig.~\ref{fig:core_algorithm}), 
a method for jointly co-optimizing morphology and control by differentiating task objectives through rigid-body dynamics and contact. 
To do so, 
FORM 
leverages short-horizon differentiation and
represents structural variation through continuous variables over a candidate kinematic supergraph, thereby preserving pathwise morphology gradients without presupposing the agent's final topology, i.e.~the number and distribution of limbs with which it pushes and pulls against the world.

\section{Methods}
\label{sec:methods} 

\subsection{FORM: First-Order Robot Morphogenesis}
\label{subsec:form}

FORM jointly co-optimizes the effective topology, geometry and closed-loop behaviors of kinematic trees using gradient information from differentiable simulation. 
Let $s_t$, $a_t$, and
$m$ denote the state, action, and morphology, respectively.
The policy samples
$a_t\sim\pi_\theta(\cdot\mid s_t,m)$ and the simulator advances the state
as $s_{t+1}=f(s_t,a_t,m)$. 
Genotypes are sampled from a normal distribution centered at $\mu \in \mathbb{R}^d$ and mapped to physical parameters (phenotypes) through $T$, with $T(\mu)$ denoting the center morphology. We seek to maximize the expected discounted task return of the center morphology:
\[
    \max_{\theta,\mu}J(\theta,\mathcal T(\mu)),
    \qquad
    J(\theta,m)=\mathbb E\!\left[\sum_{t=0}^{T-1}\gamma^t r_t\right],
\]
where $T$ is the episode length and $\gamma$ is the discount factor.

\paragraph{Local morphology sampling.}
In each generation $k$, a fraction $c$ of the $B$ parallel environments contains robots with the center morphology $\mathcal{T}(\mu_k)$,
while the
remainder contain robots with morphologies that are determined by antithetic Gaussian sampling. 
Specifically,
for each $\epsilon_i\sim\mathcal N(0,I)$, we instantiate the pair:
\[
    \mathcal T(\mu_k+\sigma\odot\epsilon_i),
    \qquad
    \mathcal T(\mu_k-\sigma\odot\epsilon_i).
\]
Here $\sigma$ specifies the sampling scales in raw design space.
The resulting population $\{m_i\}_{i=1}^{B}$ consists of center copies
and antithetically sampled morphologies and is fixed throughout the
generation. 
This population approximates the mixed objective:
\[
    \mathcal J(\theta,\mu;c)
    =
    cJ(\theta,\mathcal T(\mu))
    +
    \frac{1-c}{2}\,
    \mathbb E_{\epsilon}
    \left[
        J(\theta,\mathcal T(\mu+\sigma\odot\epsilon))
        +
        J(\theta,\mathcal T(\mu-\sigma\odot\epsilon))
    \right].
\]
Sampling exposes the controller and critics to a neighborhood of designs
and provides local design signals when the center has weak or
uninformative contacts \citep{suh2022bundled}. A shared,
morphology-conditioned ``universal'' controller transfers control experience across
these designs
\citep{Yu-RSS-17,gupta2022metamorph,huang2020onepolicy,yuan2022transformact,li2025generating}.
Adjusting $c$ balances direct training of the central form with exploration of
nearby morphologies.

\paragraph{Short-horizon objectives.}
Following SHAC \citep{xu2022accelerated}
and related first-order gradient-based methods
\citep{georgiev2024adaptive,xing2024stabilizing}, 
we split
each episode into $N=T/H$ horizons of $H$ steps. For horizon
$n\in\{0,\ldots,N-1\}$, let $t_n=nH$ denote its starting time step. A terminal value estimate provides
the continuation estimation of future objective beyond the simulated horizon. The resulting objectives for morphology optimization and entropy-regularized policy optimization are:
{
\[
\begin{aligned}
    \mathcal J_n^{\morphsup}
      &=\frac{1}{B}\sum_{i=1}^{B}
        \left[\sum_{h=0}^{H-1}\gamma^h r_{t_n+h,i}
          +\gamma^H V^{\morphsup}(s_{t_n+H,i},m_i)\right],\\
    \mathcal J_n^{\policysup}
      &=\frac{1}{BH}\sum_{i=1}^{B}
        \left[\sum_{h=0}^{H-1}\gamma^h
          (r_{t_n+h,i}+\alpha\widehat h_{t_n+h,i})
          +\gamma^H V^{\policysup}(s_{t_n+H,i},m_i)\right].
\end{aligned}
\]
}%
Here $V^{\morphsup}$ estimates task return, while $V^{\Pi}$ estimates
entropy-augmented return. Following \cite{xing2024stabilizing},
$\widehat h_t$ is a scaled policy
entropy; the temperature $\alpha$ is adapted using the unscaled entropy
estimate and target entropy. Both critic families are trained using TD($\lambda$) targets
\citep{sutton1988learning}, with their respective reward signals.

\paragraph{Policy and morphology updates.}

The two objectives yield the first-order gradients:
\[
    g_\theta^{(n)}=\nabla_\theta\mathcal J_n^{\Pi},
    \qquad
    g_\mu^{(n)}=\nabla_\mu\mathcal J_n^{\mathrm M},
    \qquad
    \bar g_\mu=\frac{1}{N}\sum_{n=0}^{N-1}g_\mu^{(n)}.
\]
We update the policy after every horizon and the design center once per
generation using $\bar g_\mu$. Thus, the averaged morphology gradients
aggregate morphology-relevant information from the successive controllers encountered within each generation.
When computing $g_\mu^{(n)}$, policy and critic parameters are treated as constants, while
derivatives through their state and morphology inputs are retained.
When computing $g_\theta^{(n)}$, morphology and critic weights are treated as constants as well.
At each horizon boundary, we detach the simulated state to truncate temporal gradients and reapply the differentiable morphology model to rebuild the gradient path from $\mu$ to the physical parameters for the next horizon. Algorithm~\ref{alg:form} and  Figure~\ref{fig:core_algorithm}
summarize the
resulting update cycle from $\mu_k$ to $\mu_{k+1}$.

\begin{algorithm}[t]
\caption{FORM: First-Order Robot Morphogenesis}
\label{alg:form}
\begin{algorithmic}[1]
\Require Initial design center $\mu_0$, policy parameters $\theta$, and two critic families
\Ensure Final design center $\mu_K$ and policy parameters $\theta$
\State Warm up the policy and critics with $\mu_0$ fixed
\For{$k=0,\ldots,K-1$}
    \State Choose the center fraction and sample the population $\{m_i\}_{i=1}^{B}$
    \State Reset the environments and initialize the morphology-gradient accumulator \(G_\mu \leftarrow 0\)
    \For{$n=0,\ldots,N-1$}
        \State Collect an $H$-step differentiable rollout with the population fixed
        \State Compute $g_\theta^{(n)}$ and $g_\mu^{(n)}$
        \State $\theta\gets\operatorname{Update}_\theta(\theta,g_\theta^{(n)})$
        \State Fit both critic families and update the morphology-critic targets
        \State $G_\mu\gets G_\mu+g_\mu^{(n)}$
    \EndFor
 \State $\bar g_\mu\gets G_\mu/N$
    \State $\mu_{k+1}\gets
    \operatorname{Update}_\mu(\mu_k,\bar g_\mu)$
\EndFor
\end{algorithmic}
\end{algorithm}

\subsection{Implementation Details}
We use $B=64$ parallel environments, $T=320$ control steps per generation,
and $H=8$ steps per horizon. Training begins with 16 warm-up episodes,
during which the center is fixed and neighboring morphologies are
resampled each episode, followed by $K=256$  generations of morphological evolution.
The sampling scales $\sigma$ remain fixed during the mixed-population phase,
and each sampled population is held for one generation. Policy optimization follows Soft Analytic Policy Optimization (SAPO; \cite{xing2024stabilizing}), while morphology updates use Adam with $(\beta_1,\beta_2)=(0,0)$. Further optimization details are provided in Appendix \ref{app:implementation-settings}.

\paragraph{Center adjustment.}
We adapt the center fraction using the mean intragenerational fitness
$R_{\mathrm{center}}$ of the center environments. At the end of each generation, we update an exponential moving average of competence, $\bar q$, and map
it to the center-fraction range:
\[
    \bar q\gets0.9\bar q+0.1\operatorname{clip}
      \!\left(\frac{R_{\mathrm{center}}}{R_{\mathrm{ref}}},0,1\right),
    \qquad c=0.125+0.625\bar q,
\]
with $R_{\mathrm{ref}}=1.0$. Higher competence allocates more environments
to the center. For the final 64 design updates, all environments use the
center morphology ($c=1$). 
Since FORM obtains pathwise morphology gradients directly
from rollouts, both morphology and policy optimization
can continue without sampling alternative designs.

\subsubsection{Model Structure}
We parameterize \(\pi_\theta\) as a tanh-squashed Gaussian policy and maintain two LayerNorm twin-critic families, one for the entropy-augmented policy return and one for the task-only morphology return. As in SAPO \citep{xing2024stabilizing}, the policy objective uses the mean of its twin-critic predictions, while its TD targets use their minimum. For morphology optimization, both the objective and its TD targets use the minimum of two Polyak-averaged morphology-critic target predictions. Network architectures and optimization hyperparameters are provided in Tables ~\ref{tab:networks} and ~\ref{tab:morph-optim}.

\subsubsection{Simulator Environment}
We implement articulated dynamics in Newton \citep{newton2025}, which is
built on Warp \citep{warp2022}. 
A custom PyTorch autograd function connects
policy and morphology tensors to Warp's simulation tape, inspired by the
PyTorch--Warp interface implemented by \cite{xing2024stabilizing}.
Genotype-to-phenotype matrix products and their backward passes use
IEEE FP32. 
Capsule-endpoint contacts use a fixed slot structure, with contact geometry recomputed from the current state and morphology at every simulation step. We use a local implicit tangential-friction update to handle small effective contact masses; see Appendix C for further simulator details.

\begin{table}[!b]
    \centering
    \small
    \vspace{-2em}
    \caption{Morphology parameters}
    \label{tab:morph_params}
    \begin{tabularx}{\linewidth}{
        @{}l >{\raggedright\arraybackslash}X
        l >{\raggedright\arraybackslash}X@{}
    }
        \toprule
        Symbol & Meaning & Symbol & Meaning \\
        \midrule
$L_c$     & Root length
    & $\zeta_i$     & Meridional attachment coordinate \\
$r_c$     & Root radius
    & $\phi_i$      & Attachment azimuth \\
$L_i$     & Nominal appendage length
    & $\beta_{m,i}$ & Meridional tilt \\
$r_i$     & Nominal appendage radius
    & $\beta_{c,i}$ & Circumferential tilt \\
$p_i$     & Appendage presence
    & $\eta_i$      & Hip-axis orientation \\
        \bottomrule
    \end{tabularx}
\end{table}

\subsection{Robot Design}

We represent robot morphology using a capsule-shaped root link and a set of
candidate articulated appendages.  The root
length and radius, $(L_c,r_c)$, together with eight parameters per appendage,
$(L_i,r_i,\zeta_i,\phi_i,p_i,\beta_{m,i},\beta_{c,i},\eta_i)$,
define morphology $m$. These variables specify appendage
size, attachment location, presence, deployment orientation, and hip-axis
orientation (see
Table~\ref{tab:morph_params}).

Presence $p_i$ provides a continuous relaxation within a fixed kinematic
supergraph. It scales motor torque capacity, masks joint-position and
joint-velocity observations, and controls geometry through
\[
    g(p)=0.25+0.75p,
    \qquad
    w(p)=\frac{p^2}{p^2+0.125^2}.
\]
The geometry scale $g(p)$ multiplies each appendage's length and radius,
preserving a nonzero minimum size. As the docking weight $w$ decreases,
the hip moves toward the root center and the rest direction of the proximal segment 
rotates toward the root link's $+x$-axis. Low-presence links can subsequently
be pruned, as evaluated in the experiments.

The map $\mathcal T$ transforms each bounded design variable
$x\in[l_x,u_x]$ as
\[
x = l_x + (u_x-l_x)\operatorname{sigm}(\mu_x),
\]
where $\operatorname{sigm}(z)=(1+e^{-z})^{-1}$ denotes the logistic
sigmoid. Attachment azimuths are instead treated as periodic variables. The presence is decoded as $p= \operatorname{sigm}(\mu_p)$, with its logit restricted
to $[-3,3]$. Appendices~\ref{app:robot-morphology} and~B give the complete
geometric construction and actuator model.

\begin{figure}[!t]
    \centering
    \includegraphics[width=\textwidth]{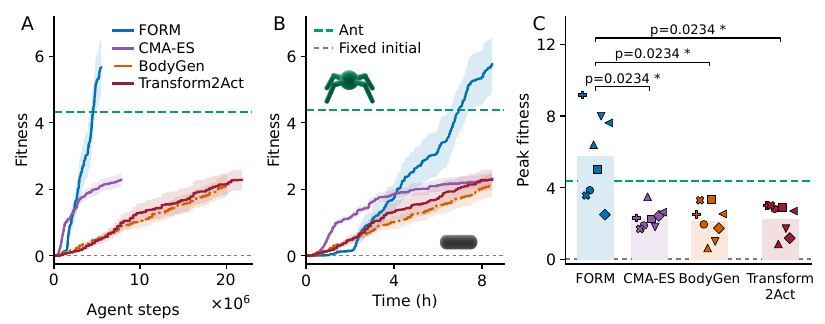}
    \vspace{-2em}
    \caption{\textbf{FORM increases the evolvability of agile legged robots.}
    FORM was compared against popular 
    gradient-free (CMA-ES) and gradient-estimating (BodyGen and Transform2Act)
    alternatives 
    across eight evolutionary trials with matched initializations. 
    Curves show peak fitness by agent steps (\textbf{A}) and wall-clock time (\textbf{B}),
    averaged across trials
    with shaded regions indicating standard error of the mean.
    Peak fitness is the cumulative max fitness within each trial.
    All trials were terminated at the end of a common wall-clock budget of 8.46 hours. 
    The green dashed line indicates the fitness achieved by training controllers for a fixed quadrupedal (``Ant'') morphology
    and the gray dotted line indicates the same for the initial morphology.
    FORM outperformed the alternatives in every trial (\textbf{C}),
    which are represented by different markers (in C,
    with bars averaging across trials).
    P-values were computed by two-sided Wilcoxon matched-pairs signed-rank tests  and adjusted using Holm’s method across the three comparisons with FORM. 
    }
    \label{fig:results_full}
\end{figure}

\begin{figure}[!t]
    \centering
    \includegraphics[width=\textwidth]{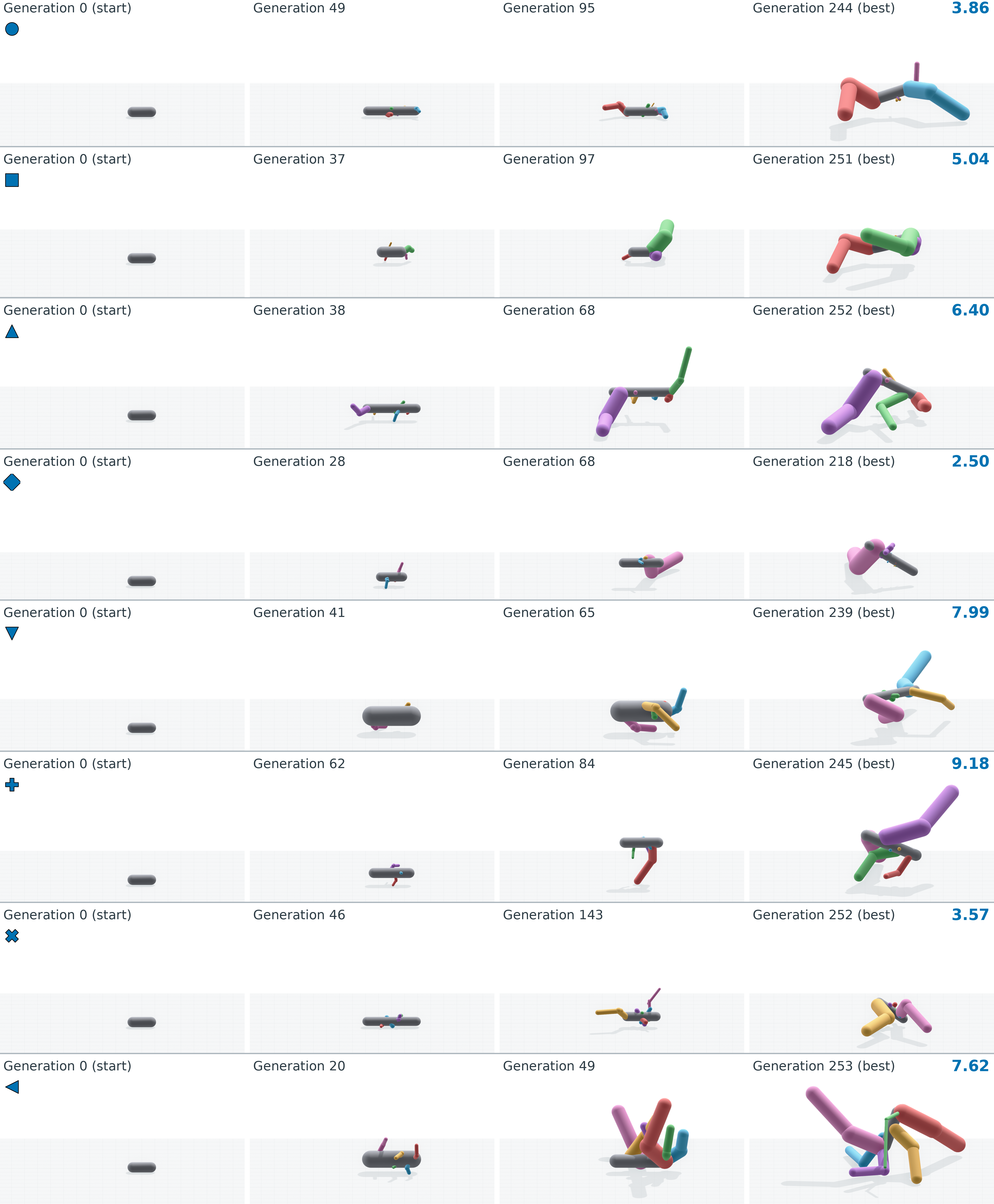}
        \vspace{-1em}
    \caption{\textbf{Eight independent phylogenies.} 
    Each row shows a different evolutionary trial, each starting from the same immotile link (\textit{left}) and ending with a unique design (\textit{right}). Blue numbers indicate the peak fitness achieved in each trial.} 
    \label{fig:robot_gallery}
    \vspace{-1em}
\end{figure}

\section{Results}
\label{sec:results}

\subsection{Experimental setup}
\label{sec:exp_setup}

FORM operates on a chosen candidate kinematic supergraph. In our main experiments, the supergraph consists of a capsule root and can express up to six articulated appendages, yielding a \(50\)-dimensional design space. At initialization, the candidate links are small and fully contained within the root, so the robot has no expressed appendage. For each seed, the attachment and orientation variables \((\zeta_i,\phi_i,\beta_{m,i},\beta_{c,i},\eta_i)\) are sampled uniformly from their admissible ranges, rejecting configurations in which any link protrudes beyond the root; size and presence variables use their fixed initial values. Thus, all runs begin with the same capsule morphology but different internal candidate-link configurations.

We focus on flat-ground locomotion and also evaluate
FORM on stairs (Appendix~\ref{app:stairs}). In both settings, the reward is only forward displacement along the global \(x\)-axis,
\[
r_t=x_{t+1}-x_t,
\]
where $x_t$ denotes the root body's world-frame
$x$-coordinate at time step $t$. Each episode lasts 320 control steps, and fitness is measured as the undiscounted episodic return, i.e., the net forward displacement. At reset, all joint offsets from the rest configuration and generalized velocities are zero, and the root height is determined by the static-preload initialization described in Appendix~\ref{app:simulator}.
In the main flat-ground experiments, the policy receives a $91$-dimensional observation,
\[
o_t=
[h_t,\,
(q_t^{\mathrm{root}})^\top,\,
(\nu_t^{\mathrm{root}})^\top,\,
(\tilde p\odot\dot q_t)^\top,\,
(\tilde p\odot q_t)^\top,\,
c(m)^\top]^\top.
\]
This observation comprises root height $(1)$, root orientation $(4)$, root generalized
velocity $(6)$, presence-weighted joint velocities $(12)$ and positions
$(12)$, and a $56$-dimensional morphology encoding.
Here
\(\tilde p=[p_1,\ldots,p_6,p_1,\ldots,p_6]^\top\)
denotes the
joint-presence mask.
The morphology encoding $c(m)$ is obtained from the $50$-dimensional
design by representing each of the six attachment azimuths as a
sine--cosine pair; presence is encoded as $2p_i-1$, and the remaining
coordinates are normalized to their design ranges.
Only the $35$ dynamic-state features use running-statistic normalization.

We compare FORM with CMA-ES \citep{hansen2001completely}, BodyGen \citep{lu2025bodygen}, and Transform2Act \citep{yuan2022transformact} over eight matched initialization seeds using the same morphology parameterization. After the same 16-episode warmup, each CMA-ES generation uses 56 candidate morphologies and 8 center copies; only candidate fitness values update the CMA-ES distribution, while all 64 rollouts train the controller and critics. 
Unlike FORM, which can continue optimizing morphology
through pathwise gradients even when all environments
use the same center design ($c=1$), CMA-ES relies on
evaluations of sampled candidate morphologies to update
its search distribution. Without such evaluations,
CMA-ES cannot continue optimizing morphology.
For a fair comparison that preserves CMA-ES's ability
to optimize morphology throughout training, we therefore
keep CMA-ES at FORM's initial center fraction of $c=0.125$ in the main comparison.
To examine the effect of this allocation choice,
we additionally compare both methods under fixed and
competence-based center allocation in
Appendix~\ref{app:center_schedule}.

We adapt BodyGen and Transform2Act to the same candidate
supergraph and simulation environment, retaining their respective
policy architectures, PPO objectives, and credit-assignment
mechanisms while omitting discrete topology construction.

For both the agent-step and wall-clock comparisons,
we use observations recorded before a common
elapsed-time cutoff of 8.46 hours, corresponding to
the minimum completed runtime across all trials.

Training and baseline settings are detailed in Appendices ~\ref{app:training_environment} and~\ref{app:implementation-settings}. Fixed-morphology references are the initial design and the fixed Ant-inspired morphology (Fig.~\ref{fig:ant_baseline}), trained with four controller seeds (Fig.~\ref{fig:results_full}; Appendix \ref{app:implementation-settings}).  
For each seed of FORM and CMA-ES, we compute the peak fitness
as the cumulative maximum of the mean training fitness of the center cohort. For each seed of BodyGen and Transform2Act, we
 periodically evaluate the mean-action design
with deterministic control in 64 parallel environments
and take the cumulative maximum of the mean evaluation
fitness. We then report the mean and standard error of the peak fitness across seeds.

\subsection{Locomotion and morphological development}

Fig.~3A,B shows that CMA-ES improves more rapidly initially, whereas FORM continues improving after CMA-ES begins to plateau.

Within the shared fixed-supergraph setting and a common wall-clock budget of 8.46 hours,
FORM reaches a mean peak  fitness of
\(5.77\pm0.85\), compared with
\(2.32\pm0.20\) for CMA-ES,
\(2.13\pm0.35\) for adapted BodyGen, and
\(2.29\pm0.31\) for adapted Transform2Act
(mean \(\pm\) s.e. across eight seeds).
FORM achieves this advantage with fewer training agent steps and outperforms each co-design baseline in all eight matched runs
(Fig.~\ref{fig:results_full}(C);
 two-sided exact
Wilcoxon signed-rank tests, Holm-adjusted $p=0.0234$
for each of the three comparisons).

Five of the eight FORM runs also exceed the fixed Ant reference. In contrast, training the controller with the
initial morphology fixed yields negligible forward movement over the training budget.

Despite its higher mean performance, FORM exhibits
greater variability across seeds than baselines. We also assessed rollout repeatability and friction
sensitivity (Appendix~\ref{app:independent_eval}). Additional comparisons with discrete topology construction enabled also show higher mean fitness for FORM under matched agent-step budgets (Appendix \ref{app:discrete_topology}).

Figure~\ref{fig:robot_gallery} traces morphological development from the same
immotile link. Across runs, morphological appendages emerge
as candidate articulated structures grow beyond the root, yielding distinct
articulated bodies. The rightmost snapshots show each run's best checkpoint;
matching markers identify the corresponding runs in
Figure~\ref{fig:results_full}(C). These trajectories show that the same candidate
kinematic supergraph can yield diverse agile morphologies under the same
forward-displacement objective.

\begin{figure}[!t]
    \centering
    \includegraphics[width=\textwidth]{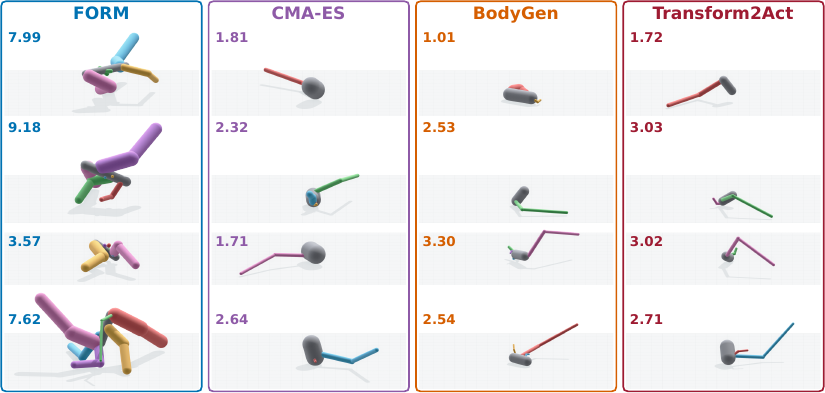}
    \vspace{-1em}
    \caption{
 \textbf{FORM yields better, more interesting robots.}
    Each column shows a representative sample of designs obtained by gradient-based evolution (FORM) or popular alternatives that either ignore gradients (CMA-ES) or estimate them (BodyGen, Transform2Act).
    Each row shows the best design from the same
    matched initialization. The number in each panel indicates the corresponding peak fitness.
    }
    \label{fig:atlas_comp}
    \vspace{-1em}
\end{figure}

Figure~\ref{fig:atlas_comp} further compares selected
morphologies across all four methods for four matched
initialization seeds. In these examples, FORM develops
thicker, more prominent appendages, whereas the baselines
generally produce thinner, more sparsely developed limbs.

\subsection{Ablations}

\begin{figure}[!t]
    \centering
    \includegraphics[width=\textwidth]{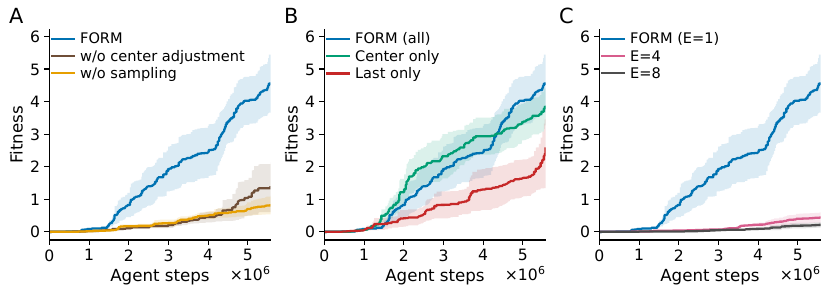}
\caption{\textbf{Ablations of FORM design choices.}
(\textbf{A:}) \textit{w/o center adjustment} keeps 8 of 64 environments at the center morphology (\(c=0.125\));
\textit{w/o sampling} assigns all environments to the center (\(c=1\)).
(\textbf{B:}) 
\textit{Center only} uses gradients only from the center cohort;
\textit{Last only} uses only the final horizon of each episode.
(\textbf{C:}) The number of controller-training episodes, $E\in\{1,4,8\}$, between consecutive morphology updates.
Curves show peak fitness averaged across four evolutionary trials.
}
    \label{fig:ablations}
\end{figure}

We compare three groups of variants using four matched initialization
seeds and a common budget of $5.57$ million agent steps
(Fig.~\ref{fig:ablations}).

\paragraph{Morphology sampling and center allocation.}
FORM adaptively increases the center fraction as
$c_k = 0.125 + 0.625\bar q_k$ during the mixed-population phase and
sets $c_k=1$ for the final 64 updates.
We compare this schedule with a fixed $c=0.125$
(\emph{w/o center adjustment}) and with $c=1$ throughout training
(\emph{w/o sampling}).
These variants attain mean peak fitness values of $1.37$ and $0.82$,
respectively, compared with $4.55$ for FORM
(Fig.~\ref{fig:ablations}(A)).
Thus, maintaining neighboring sampled designs is important, while
progressively reallocating environments toward the center provides an
additional benefit.

\paragraph{Morphology-gradient aggregation.}
FORM aggregates morphology gradients across both the robot population
and the $N$ short horizons of each episode.
Let $\mathcal C_k$ denote the center cohort at design-update episode $k$,
with $|\mathcal C_k|=c_kB$.
\emph{Center only} replaces the population gradient with
\[
g_{\mu,\mathrm{center}}^{(n)}
=
\frac{1}{|\mathcal C_k|}
\sum_{i\in\mathcal C_k} g_{\mu,i}^{(n)},
\]
while retaining sampled morphologies for controller training, and reaches
$3.84$ compared with $4.55$ for FORM.
\emph{Last horizon only} instead uses
$\bar g_\mu=g_\mu^{(N-1)}$ rather than averaging over all $N$ horizons,
and reaches $2.56$ (Fig.~\ref{fig:ablations}(B)).
Gradients from sampled morphologies provide a modest improvement,
whereas aggregating morphology gradients across all horizons has a
substantially larger effect.

\paragraph{Controller--morphology update interval.}
Let $E$ denote the number of controller-training episodes between
morphology updates, with FORM using $E=1$.
For $E=4$ or $8$, each population remains fixed for multiple episodes
and only the final episode contributes the morphology gradient.
Under the same interaction budget, this reduces the number of morphology
updates from $256$ to $64$ or $32$, respectively.
The resulting fitness values are $0.44$ and $0.22$
(Fig.~\ref{fig:ablations}(C)), showing that longer morphology-hold
intervals substantially reduce performance within the available
training budget.

Additional experiments examine FORM's sensitivity to hyperparameters (Appendix ~\ref{app:hyperparameter_sensitivity}) and demonstrate the benefit of jointly optimizing appendage presence and the remaining morphology parameters (Appendix ~\ref{app:presence_abaltion}).

\subsection{The effect of vestigial limbs}
\begin{figure}[!t]
    \centering
    \includegraphics[width=\textwidth]{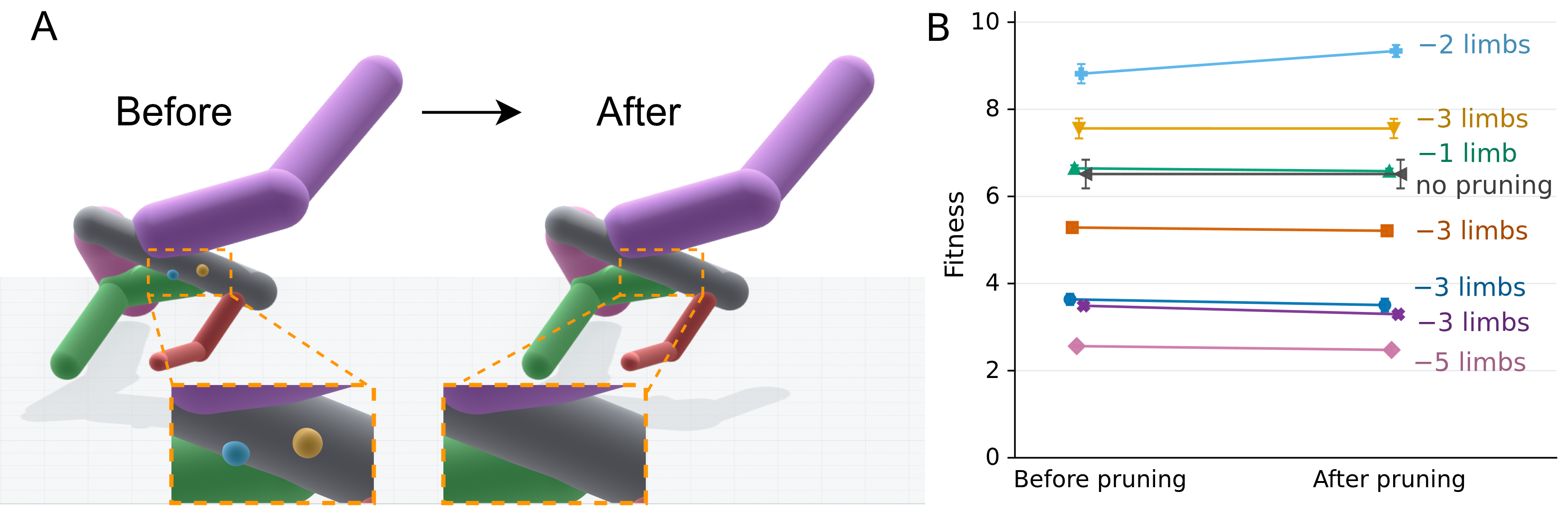}
            \vspace{-1em}
\caption{\textbf{Pruning vestigial limbs.}
Very small limb buds with
presence $p_i < 0.1$ were removed to measure how (if at all) they contributed to behavior (\textbf{A}).
The learned controller was not retrained after pruning;
the observation and action
channels of pruned limbs were masked to zero.
Points in (\textbf{B}) show mean fitness with standard-error bars of eight paired stochastic rollouts; annotations indicate the
number of small limbs removed from each robot.
}
    \label{fig:prune_results}
\end{figure}
We measured the contribution of very small appendages with
$p_i<0.1$ by pruning them from the evolved morphologies
(Fig.~\ref{fig:prune_results}). Pruning removes the two links, joints,
and actuators of each selected appendage. 
We reuse the learned controller
and its morphology-conditioning input, filling missing joint-state
entries with zeros before normalization and discarding commands for
removed joints.

Pruning removes $20$ of the $48$ candidate appendages across the eight
designs, leaving between one and six appendages per robot. Seven designs
lose one to five appendages, while one requires no pruning. We evaluate
each original--pruned pair over eight paired stochastic rollouts using
the same action-noise realizations. Mean  fitness
changes from $5.564$ before pruning to $5.560$ afterward. 

We further assess these reduced designs with newly trained controllers
(Fig.~\ref{fig:prune_retrain}; Appendix~\ref{app:pruning_retrain}). After fixing
each evolved morphology and training a fresh controller for $256$
episodes per environment, mean 
peak fitness values reach $6.72\pm0.93$ (mean ± s.e.)
before pruning and $6.96\pm1.05$ after pruning. Both exceed the Ant
reference of $4.32$ at the same agent-step budget.

\section{Discussion}
\label{sec:discussion}

In this paper, we demonstrated for the first time the end-to-end differentiable co-design of morphology and control in agile rigid-bodied robots.
Our approach (FORM; Fig.~\ref{fig:core_algorithm}) 
efficiently generated a diversity of novel body plans (Fig.~\ref{fig:robot_gallery}) and gaits (Fig.~\ref{fig:teaser}).
Under matched interaction and wall-clock budgets, FORM yielded robots with much higher fitness than 
alternative methods that approximate design gradients 
or 
presuppose a canonical quadrupedal layout
(Fig.~\ref{fig:results_full}).

There were several limitations of FORM which could be overcome in future work.
First, the design space was restricted to capsule primitives and predefined candidate kinematic supergraphs. Although FORM can accommodate different candidate supergraphs, including hierarchical branching
structures (Appendix ~\ref{app:supergraphs}), the candidate connectivity needs to be specified before evolution.
Robots with more intricate morphologies have been evolved \citep{li2025generating,wang2026ecomoe}, 
but they did so inefficiently 
in non-differentiable environments.

A second, more important limitation was that the agile agents that evolved in this paper were not realized as physical robots \citep{yu2026reconfigurable}.
However, we did attempt to make the virtual environment and dynamics realistic, at least on visual inspection.
Successful sim2real transfer is likely to require 
domain randomization \citep{peng2018sim}
as well as
system identification of joint dynamics
and
manual correction of mass, actuator torque, and joint range of motion, based on empirical measurements.

Despite these limitations, the results show that evolution can be represented as a differentiable process in a much wider array of morphologies and behaviors than was previously believed to be possible.

\section*{Acknowledgments}

This research was supported by
NSF awards 2331581 and 2440412,
and TWCF award 20650.

\bibliography{main}
\bibliographystyle{iclr2027_conference}

\clearpage
\appendix

\section{Robot Morphology}
\label{app:robot-morphology}

The candidate kinematic supergraph comprises a capsule-shaped root link and a set of
candidate articulated appendages.  Each appendage can be split into a proximal segment with hip hinge, and a distal segment with knee hinge. The root is encoded by the root dimensions $(L_c,r_c)$. Each appendage $i$ is represented using  $(L_i,r_i)$ for the nominal appendage size, $(\zeta_i,\phi_i)$ for surface attachment, $p_i$ for presence, $\beta_{m,i},\beta_{c,i}$ for orientation, and  $\eta_i$ for hip axis.

\paragraph{Surface attachment chart.} The root link is aligned with the $x$-axis and centered at the origin. We parameterize its surface by meridional arclength and circumferential angle.
For appendage $i$, define
\begin{equation*}
    \xi_i=\zeta_i(L_c+\pi r_c),\qquad
    \xi_r=\frac{\pi r_c}{2},\qquad
    \xi_f=\xi_r+L_c,
\end{equation*}
where $\xi_i$ is measured from the rear pole and $\xi_r,\xi_f$ mark the
rear-cap/cylinder and cylinder/front-cap junctions of a capsule, respectively. The axial and radial coordinates are then
\begin{equation*}
    (x_i,\rho_i)=
    \begin{cases}
      \left(-\dfrac{L_c}{2}-r_c\cos\dfrac{\xi_i}{r_c},\;
             r_c\sin\dfrac{\xi_i}{r_c}\right),
        & \xi_i<\xi_r,\\[4pt]
      \left(-\dfrac{L_c}{2}+\xi_i-\xi_r,\;r_c\right),
        & \xi_r\leq\xi_i\leq\xi_f,\\[4pt]
      \left(\dfrac{L_c}{2}+r_c\sin\dfrac{\xi_i-\xi_f}{r_c},\;
             r_c\cos\dfrac{\xi_i-\xi_f}{r_c}\right),
        & \xi_i>\xi_f.
    \end{cases}
\end{equation*}
The corresponding surface attachment point is
\begin{equation*}
    \mathbf{u}_i =
    \begin{bmatrix}
        x_i \\
        \rho_i\sin\phi_i \\
        -\rho_i\cos\phi_i
    \end{bmatrix}
\end{equation*}
Let $\mathbf{t}_{m,i}=\partial\mathbf{u}_i/\partial\xi_i$ be the unit
meridional tangent, and let
$\mathbf{t}_{c,i}=(0,\cos\phi_i,\sin\phi_i)^{\mathsf T}$ be the unit
circumferential tangent. The outward normal is
$\mathbf{n}_i=\mathbf{t}_{c,i}\times\mathbf{t}_{m,i}$.
Writing $\mathcal{N}(\mathbf{v})=\mathbf{v}/\|\mathbf{v}\|$, the deployed
appendage direction $ \mathbf{d}^{\mathrm{dep}}_i $and hip axis $\mathbf{a}^{\mathrm{dep}}_{h,i}$ are 
\begin{align*}
    \mathbf{d}^{\mathrm{dep}}_i
       &=\mathcal{N}\!\left(\mathbf{n}_i
          +\tan\beta_{m,i}\,\mathbf{t}_{m,i}
          +\tan\beta_{c,i}\,\mathbf{t}_{c,i}\right),\\
    \widetilde{\mathbf{a}}_{h,i}
       &=\cos\eta_i\,\mathbf{t}_{c,i}
          +\sin\eta_i\,\mathbf{t}_{m,i},\\
    \mathbf{a}^{\mathrm{dep}}_{h,i}
       &=\mathcal{N}\!\left(\widetilde{\mathbf{a}}_{h,i}
          -\bigl(\widetilde{\mathbf{a}}_{h,i}^{\mathsf T}
            \mathbf{d}^{\mathrm{dep}}_i\bigr)
            \mathbf{d}^{\mathrm{dep}}_i\right).
\end{align*}
These vectors define the right-handed deployed frame
\begin{equation*}
    R_i=\begin{bmatrix}
      \mathbf{d}^{\mathrm{dep}}_i\times\mathbf{a}^{\mathrm{dep}}_{h,i}
      &\mathbf{a}^{\mathrm{dep}}_{h,i}&-\mathbf{d}^{\mathrm{dep}}_i
    \end{bmatrix},
\end{equation*}
whose columns are the local \(+x,+y,+z\) axes. Thus the local $-z$ direction points along the appendage and the local $+y$
direction is the hip hinge axis.

\paragraph{Nominal two-segment geometry.}
The nominal appendage length is split into proximal ($p$) and distal ($d$) segments as
\begin{equation*}
    L_{p,i}=\alpha L_i,\qquad L_{d,i}=(1-\alpha)L_i,
    \qquad \alpha=0.40.
\end{equation*}
For a capsule of cylindrical length $L$ and radius $r$, its volume is
$V(L,r)=\pi r^2L+\frac{4}{3}\pi r^3$.
We set the nominal segment radii to
\begin{equation*}
    \bar r_{p,i}=\lambda_i r_i,\qquad
    \bar r_{d,i}=\kappa\lambda_i r_i,\qquad \kappa=0.85,
\end{equation*}
where the positive scale $\lambda_i$ satisfies
\begin{equation*}
    V(L_{p,i},\bar r_{p,i})+V(L_{d,i},\bar r_{d,i})=V(L_i,r_i).
\end{equation*}
$\lambda_i$ is computed using Newton's method.

\paragraph{Continuous presence and docking.}
Presence affects geometry and attachment through two distinct functions, presence gate $g(p)$ and docking weight $w(p)$, by defining
\begin{equation*}
\label{eq:a1-presence-gates}
    g(p_i)=g_{\min}+(1-g_{\min})p_i,\qquad
    w(p_i)=\frac{p_i^n}{p_i^n+h^n},
\end{equation*}
with $g_{\min}=0.25$, $h=0.125$, and $n=2$.
The geometry gate scales both the length and radius of each segment:
\begin{equation*}
    \ell_{s,i}=g_i L_{s,i},\qquad
    r_{s,i}=g_i\bar r_{s,i},\qquad s\in\{p,d\}.
\end{equation*}
The docking weight controls the hip position, segment orientation, and joint
anchors. Define a docked frame
\begin{equation*}
    R_i^{\mathrm{dock}}=
    \begin{bmatrix}
       \mathbf{e}_x\times\mathbf{t}_{c,i}&\mathbf{t}_{c,i}&-\mathbf{e}_x
    \end{bmatrix},
\end{equation*}
where \(\mathbf e_x=(1,0,0)^\top\) is the unit vector along the root \(+x\)-axis, so that its appendage direction is the root $+x$ axis. The actual proximal
segment rest frame and hip pivot are
\begin{equation*}
    \widehat R_i=\operatorname{Slerp}(R_i^{\mathrm{dock}},R_i;w_i),
    \qquad \mathbf{h}_i=w_i\mathbf{u}_i,
\end{equation*}
where interpolation is implemented using shortest-path spherical linear interpolation (SLERP). Thus, decreasing presence moves the hip toward the root
center and rotates the appendage toward its docked orientation. 

The continuous representation enables continuous optimization over both topological and geometric changes. Presence is
decoded from a logit clamped to $[-3,3]$, giving
$p_i\in[\operatorname{sigm}(-3),\operatorname{sigm}(3)]\approx[0.0474,0.9526]$.
Here, $\operatorname{sigm}$ is the  sigmoid function.

\paragraph{Rest-pose joint geometry.}
In the zero-joint-angle pose, the proximal and distal directions are
\begin{equation*}
    \widehat{\mathbf{d}}_{p,i}=-\widehat R_i\mathbf{e}_z,
    \qquad
    \widehat{\mathbf{d}}_{d,i}
      =-\widehat R_i\operatorname{Rot}(\chi_i\mathbf{e}_x,b)\mathbf{e}_z,
\end{equation*}
where $\mathbf{e}_x,\mathbf{e}_y,\mathbf{e}_z$ are the standard basis
vectors, $\chi_i\in\{-1,+1\}$ fixes knee chirality, and
$\operatorname{Rot}(\chi_i\mathbf{e}_x,b)$ applies the fixed
rest bend $b=55^\circ$ in the proximal frame. The hip and knee axes in the
root frame are $\widehat R_i\mathbf{e}_y$ and
$\chi_i\widehat R_i\mathbf{e}_x$, respectively.
The anchor fractions along each cylindrical centerline 
satisfy
\begin{equation*}
    f_{hp,i}=f_{kd,i}=\frac{1-w_i}{2},
    \qquad
    f_{kp,i}=\frac{1+w_i}{2},
\end{equation*}
with subscripts denoting the joint ($h$: hip, $k$: knee) and segment
($p$: proximal, $d$: distal). Thus the knee pivot is
$\mathbf{k}_i=\mathbf{h}_i+w_i\ell_{p,i}\widehat{\mathbf{d}}_{p,i}$.
\section{Actuator}

We use position control with morphology-dependent motor capacities and PD
gains. Each policy action specifies a target joint angle; the resulting
PD torque is constrained by a symmetric torque--speed envelope and the
appendage's presence. The hip and knee of appendage $i$ share the same presence $p_i$.

\paragraph{Nominal motor capacity.}
Motors are sized using the nominal segment lengths $L_{p,i},L_{d,i}$
and nominal masses $\bar m_{p,i},\bar m_{d,i}$, before applying the geometry
gate $g(p_i)=0.25+0.75p_i$. A fixed reference load is defined by
\begin{equation*}
    M_{\mathrm{ref}}=\rho_c V(L_{c,\mathrm{ref}},r_{c,\mathrm{ref}}),
    \qquad
    (L_{c,\mathrm{ref}},r_{c,\mathrm{ref}})=(0.2,0.052)\,\mathrm{m},
\end{equation*}
with root density $\rho_c$ and the capsule volume $V$ in Appendix~\ref{app:robot-morphology}. This reference remains fixed as
the actual root link dimensions change. This anchors motor sizing to a common load scale, preventing changes in root morphology from directly rescaling actuator capacity. With motor capacity coefficient
$c_\tau=4.0$ and gravitational acceleration $g_0=9.81\,\mathrm{m\,s^{-2}}$,
the nominal stall torques are
\begin{align*}
    S_{h,i}&=c_\tau g_0\left[
      \frac{M_{\mathrm{ref}}}{3}(L_{p,i}+L_{d,i})
      +\frac{\bar m_{p,i}L_{p,i}}{2}
      +\bar m_{d,i}\left(L_{p,i}+\frac{L_{d,i}}{2}\right)\right],\\
    S_{k,i}&=c_\tau g_0\left[
      \frac{M_{\mathrm{ref}}L_{d,i}}{3}
      +\frac{\bar m_{d,i}L_{d,i}}{2}\right].
\end{align*}
These load-based capacities depend on nominal appendage dimensions and are defined before presence scaling.
For either joint $j$ of appendage $i$, the effective joint armature is scaled with nominal motor capacity as
\begin{equation*}
    J_{a,j}=J_{\min}+g(p_i) \gamma_J \frac{S_j}{\omega_0^2},
    \qquad
  J_{\min}=10^{-4}\,\mathrm{kg\,m^2},\quad
    \gamma_J=1.25,\quad \omega_0=20\,\mathrm{rad\,s^{-1}}.
\end{equation*}
The positive floor maintains nonzero armature throughout the design space.

\paragraph{Position targets and PD gains.}
The policy outputs a 12-dimensional action, with one component for each hip and knee joint. For joint \(j\), let \(a_j\) denote its action component, \(q_j\) its angle, and \(\omega_j=\dot q_j\) its angular velocity. The action is mapped to a target angle within the joint limits \([q_{\min,j},q_{\max,j}]\) as
\begin{equation*}
    q_j^\star=q_{\min,j}
      +\frac{\operatorname{clip}(a_j,-1,1)+1}{2}
       (q_{\max,j}-q_{\min,j}).
\end{equation*}

We compute gains from conservative inertia proxies using the effective  masses $m_{s,i}$ and lengths $\ell_{s,i}$ of ($h$: hip, $k$: knee) after geometry scaling:
\begin{equation*}
    \widehat I_{h,i}=(m_{p,i}+m_{d,i})(\ell_{p,i}+\ell_{d,i})^2+J_{a,h,i},
    \qquad
    \widehat I_{k,i}=m_{d,i}\ell_{d,i}^2+J_{a,k,i}.
\end{equation*}
These are conservative inertia proxies rather than exact configuration-dependent joint inertias. The simulator also applies passive joint damping $b_j$. 
For position-loop natural frequency $f_p=2$ Hz, angular frequency
$\omega_p=2\pi f_p$, and damping ratio $\zeta_p=1$, the requested torque  $\tau_{\mathrm{req},j} $ of joint $j$ can be calculated by
\begin{equation*}
    K_{p,j}=\omega_p^2\widehat I_j,\qquad
    K_{d,j}=\max(0,2\zeta_p\omega_p\widehat I_j-b_j),\qquad
    \tau_{\mathrm{req},j}=K_{p,j}(q_j^\star-q_j)-K_{d,j}\omega_j.
\end{equation*}
Subtracting $b_j$ accounts for damping already supplied by the simulator.

\paragraph{Torque--speed envelope and presence.}
With the speed-dependent capacity  $$H(\omega_j)=\max(0,1-|\omega_j|/\omega_0)$$
the active motor torque with presence $p_i$ and nominal stall torque $S_j$ is
\begin{equation*}
\label{eq:a2-motor-torque}
    \tau_{\mathrm{motor},j}
      =\operatorname{clip}\!\left(
          \tau_{\mathrm{req},j},-p_iS_jH(\omega_j),
          p_iS_jH(\omega_j)\right).
\end{equation*}
The torque capacity is $p_iS_j$ at zero speed and vanishes when
$|\omega_j|\geq\omega_0$. 

\paragraph{Joint limits and differentiation.}
To maintain a comparable joint-limit response timescale across morphologies,
we scale the numerical limit stiffness and damping with the joint inertia proxy:
\begin{equation*}
    k_{\mathrm{lim},j}
    =\omega_{\mathrm{lim}}^2\operatorname{sg}(\widehat I_j),
    \qquad
    b_{\mathrm{lim},j}
    =2\zeta_{\mathrm{lim}}\omega_{\mathrm{lim}}
      \operatorname{sg}(\widehat I_j),
\end{equation*}
where $\omega_{\mathrm{lim}}=150\,\mathrm{s^{-1}}$,
$\zeta_{\mathrm{lim}}=1$, and $\operatorname{sg}$ denotes stop-gradient.
Since this morphology dependence serves only to scale the numerical
joint-limit penalty, gradients through the coefficient scaling are removed
to prevent morphology optimization from exploiting it. Other physical
actuator and damping terms remain morphology-dependent and differentiable.

\section{Simulator}
\label{app:simulator}

We simulate articulated rigid-body dynamics with a Featherstone solver
and compliant contact forces inside Newton simulator \citep{newton2025}. Each control interval of $1/60\,\mathrm{s}$
contains 32 physics substeps. Normal contact uses a penetration-dependent spring--damper model, while tangential friction uses a local implicit update followed by Coulomb saturation. For the flat-ground experiments, contacts are generated analytically between the robot's capsule endpoints and the ground plane. Self-collisions between the robot's links are disabled.

\paragraph{Normal contact.}
Let $\delta=\max(-d,0)$ be the penetration depth and $v_n$ the relative
normal velocity, positive for separation. Following DFlex \citep{xu2022accelerated},
\begin{equation*}
    F_n=k_e\delta+k_d\delta\max(-v_n,0),
\end{equation*}
where the second term provides penetration-dependent damping only during approach.
\paragraph{Local tangential stabilization.}
For a contact with tangential relative velocity
$\mathbf u\in\mathbb R^2$, let $J_t$ be the point Jacobian expressed in
the local tangent basis, and let $\mathcal M$ be the generalized mass
matrix including joint armature. The tangential Delassus operator
\begin{equation*}
    W_t = J_t \mathcal M^{-1} J_t^\top \succeq 0
\end{equation*}
maps a tangential contact force $\boldsymbol{\phi}_t$ to the corresponding
velocity change,
\begin{equation*}
    \Delta \mathbf u = \Delta t\,W_t\boldsymbol{\phi}_t .
\end{equation*}
Before Coulomb saturation, an explicit viscous friction law
$\boldsymbol{\phi}_t^n=-k_f\mathbf u^n$ gives
\begin{equation*}
    \mathbf u^{n+1}
    =
    (I-\Delta t\,k_fW_t)\mathbf u^n .
\end{equation*}
Along an eigenvector of $W_t$ with eigenvalue $\lambda\geq0$, this update
multiplies the velocity by
\begin{equation*}
    1-\chi,
    \qquad
    \chi=\Delta t\,k_f\lambda .
\end{equation*}
Hence, when $\chi>2$, the magnitude of the amplification factor
exceeds one even though the corresponding continuous dynamics are
dissipative. This can destabilize both the forward rollout and gradient
propagation. The issue is particularly relevant during morphology
optimization, where small or weakly expressed links can reduce effective
contact mass and thereby increase $\lambda$.

To stabilize these local tangential dynamics, we instead use an implicit
update. Following the use of implicit integration for frictional
dynamics ~\citep{castro2020transition,Kikuuwe2006}, we use the implicit update
\begin{equation*}
    \boldsymbol{\phi}_t^{\star}=-k_f\mathbf u^{n+1},
    \qquad
    \mathbf u^{n+1}
    =
    \mathbf u^n+\Delta t\,W_t\boldsymbol{\phi}_t^{\star}.
\end{equation*}
Combining the two gives
\begin{equation*}
    (I+\Delta t\,k_fW_t)\mathbf u^{n+1}
    =
    \mathbf u^n .
\end{equation*}
For the same eigenvector, the amplification factor becomes
\begin{equation*}
    \frac{1}{1+\chi}\in(0,1],
\end{equation*}
so the linear update cannot amplify tangential velocity.

The corresponding unsaturated trial force is
\begin{equation*}
    \boldsymbol{\phi}_t^{\star}
    =
    -k_f
    (I+\Delta t\,k_fW_t)^{-1}
    \mathbf u^n .
\end{equation*}
We then project $\boldsymbol{\phi}_t^{\star}$ onto the Coulomb disk
$\|\boldsymbol{\phi}_t\|\leq\mu_fF_n$. The implicit update therefore requires only a \(2\times2\) linear solve per contact, which is local to each contact.

\paragraph{Static preload initialization.}
Rather than performing a settling rollout, we initialize the robot with a
small static contact preload. The lowest capsule endpoint is first placed at
ground contact. We then compute a requested downward root translation
$\delta_{\mathrm{req}}$ satisfying
\begin{equation*}
    \sum_j k_j\max(\delta_{\mathrm{req}}-h_j,0)=m_{\mathrm{tot}} g_0,
\end{equation*}
where $h_j$ and $k_j$ are the initial surface gap and effective normal
stiffness of endpoint $j$ and \(m_{\mathrm{tot}}\) is the total robot mass. The applied translation is
$\delta=\min(\delta_{\mathrm{req}},5\,\mathrm{mm})$.
The preload solve is performed without gradient tracking, so the resulting
root-height offset is treated as constant with respect to morphology.
Morphology gradients during the subsequent rollout still propagate through
the morphology-dependent geometry and joint transforms.

\section{Fresh-controller retraining of learned morphologies}
\label{app:pruning_retrain}

\begin{figure}[!t]
    \centering
    \includegraphics[width=0.5\textwidth]{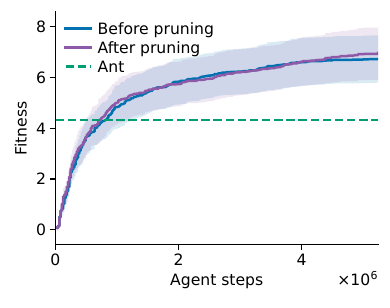}
\caption{\textbf{Fresh-controller retraining of learned morphologies.} \:
For each of the eight FORM runs, we fix the learned morphology before or after
pruning and train a new controller from scratch for 256 episodes.
Curves show the mean peak fitness  across the eight learned morphologies, with standard-error shading. The dashed
line denotes the best performance of the fixed Ant-inspired morphology under
the same training budget.
Before- and after-pruning morphologies exhibit nearly identical learning curves
and both exceed the Ant baseline, showing that the learned bodies remain
effective independently of their original co-adapted controllers and that pruning does not influence their capacity for learning.}
    \label{fig:prune_retrain}
\end{figure}

To test whether FORM discovers morphologies that remain effective independently
of their originally co-adapted controllers, we retrain a fresh controller from
scratch on each learned morphology before and after pruning
(Fig.~\ref{fig:prune_retrain}). Both variants learn to move substantially faster than the fixed Ant baseline and exhibit nearly identical learning curves, indicating
that the learned bodies remain readily trainable with new controllers and that
pruning does not noticeably influence their trainability.

\FloatBarrier

\section{Independent performance evaluation and friction sensitivity}
\label{app:independent_eval}

\begin{figure}[!t]
    \centering
    \includegraphics[width=\textwidth]{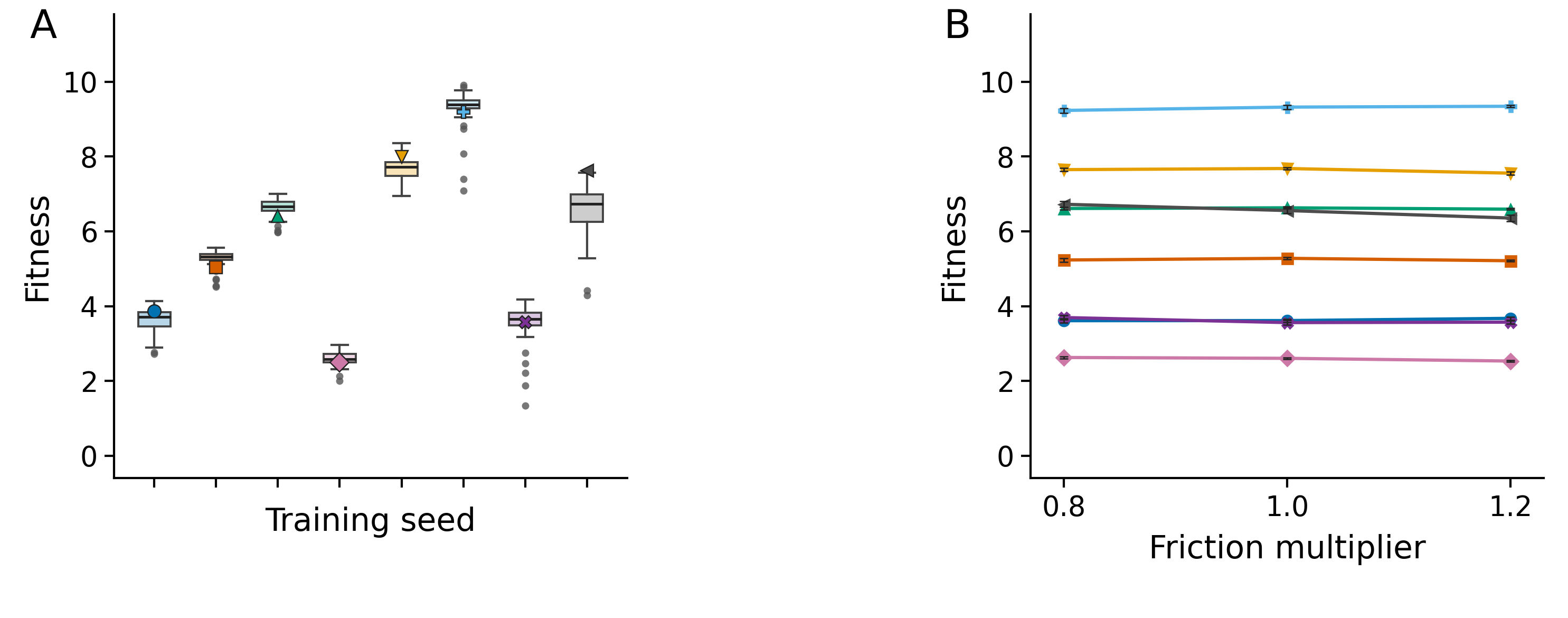}
    \caption{
    \textbf{Independent performance evaluation and friction sensitivity.}
    (A) Fitness distributions from 64 independent stochastic rollouts
    for each of the eight selected designs (box plots), compared with
    their selected peak fitness (colored markers).
    Independent fitness are generally close to the selected scores.
    (B) Mean fitness under friction multipliers of 0.8, 1.0, and 1.2,
    using 64 rollouts per design at each setting.
    Error bars indicate standard errors.
    Performance remains relatively stable across the tested
    friction variations.
    }
    \label{fig:independent_eval}
\end{figure}

To assess performance repeatability, we evaluate the eight selected morphologies with their trained controllers using 64 independent stochastic rollouts each (Figure~\ref{fig:independent_eval}A).
The resulting fitness distributions are generally close to their
selected fitness, indicating that the learned performance
is reproducible across independent rollouts.

We further evaluate friction sensitivity using multipliers of
0.8, 1.0, and 1.2, with 64 rollouts per design at each setting
(Figure~\ref{fig:independent_eval}B).
Mean fitness vary only modestly across these friction settings, suggesting
that the learned agents maintain effective locomotion beyond the
exact friction setting used during training.

\section{Effect of Center-Allocation Schedules}
\label{app:center_schedule}

In the main comparison, FORM uses competence-based center
allocation, whereas CMA-ES uses a fixed center fraction
of $c=0.125$.
This choice reflects a key difference in how the two
methods optimize morphology.
FORM obtains pathwise morphology gradients directly from
rollouts and can therefore continue optimizing
both morphology and control when $c=1$.
In contrast, CMA-ES requires evaluations of sampled
candidate morphologies to update its search distribution.
Without sampled candidates, its morphology optimization
stops, leaving only controller training.
We therefore use fixed $c=0.125$ for CMA-ES to maintain
morphology optimization throughout the post-warmup
training phase.

\begin{figure}[!t]
    \centering
    \includegraphics[width=\textwidth]{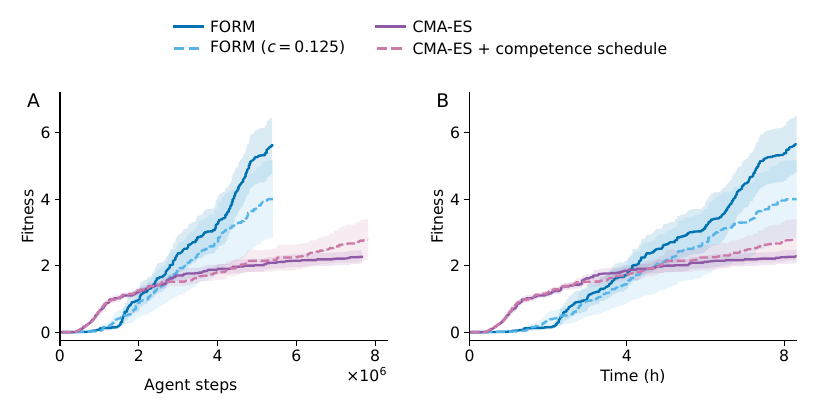}
\caption{\textbf{Effect of center-allocation schedules.}
Mean peak fitness against (A) agent steps and
(B) wall-clock time.
Solid curves show the original settings
(FORM with competence-based allocation and
CMA-ES with fixed $c=0.125$);
dashed curves show the alternative allocation
for each method. Curves show means across eight matched seeds,
with shading indicating standard errors. All four settings are evaluated at a common wall-clock cutoff of 8.31 hours.
}
    \label{fig:center_schedule}
\end{figure}

Since center allocation may also affect performance,
we additionally compare both methods under fixed
$c=0.125$ and the same competence-based allocation rule
(Fig.~\ref{fig:center_schedule}).
Across eight matched seeds, at a common wall-clock
cutoff of $8.31$ hours (compared to $8.46$ hours
in Fig.~\ref{fig:results_full}), FORM achieves higher mean peak fitness under both settings:
$4.01$ versus $2.29$ with fixed allocation, and
$5.66$ versus $2.78$ with competence-based allocation.
The fixed-$c$ FORM variant also exhibits substantial
seed-to-seed variability.
These results highlight a key advantage of FORM's
competence-based allocation: it progressively shifts
training toward the center design while pathwise gradients
allow morphology optimization to continue, even when $c=1$.

\section{Hyperparameter sensitivity}
\label{app:hyperparameter_sensitivity}

\begin{figure}[!t]
    \centering
    \includegraphics[width=\textwidth]{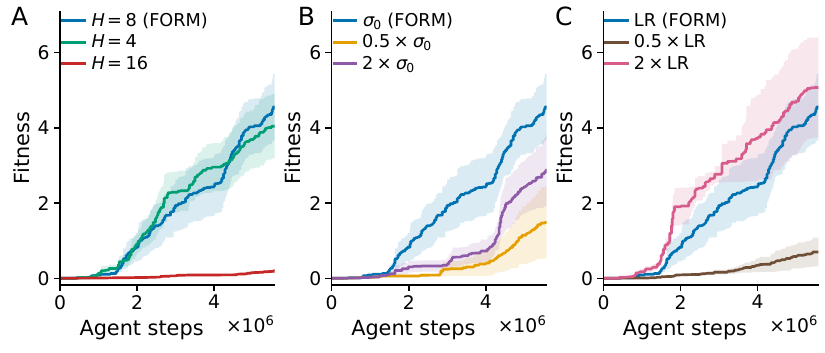}
    \caption{
    \textbf{Hyperparameter sensitivity of FORM.}
    (A) \textit{Horizon length.}
    The default $H=8$ and shorter $H=4$ achieve similar
    mean fitness, whereas $H=16$ substantially reduces performance.
    (B) \textit{Morphology sampling scale.}
    The default $\sigma_0$ outperforms both
    $0.5\sigma_0$ and $2\sigma_0$.
    (C) \textit{Morphology learning rate.}
    Halving the default learning rate reduces performance,
    whereas doubling it yields a slightly higher mean fitness.
    All curves show mean peak fitness across four
    matched seeds, with shading indicating standard errors.
    }
    \label{fig:hyperparam}
\end{figure}

We examine the sensitivity of FORM to three hyperparameters:
the horizon length ($H=4,8,16$),
morphology sampling scale ($0.5\sigma_0,\sigma_0,2\sigma_0$),
and morphology learning rate ($0.5\times,1\times,2\times$).
Here, $\sigma_0$ denotes the default sampling scale,
and the learning-rate multipliers scale FORM's original
morphology learning-rate schedule.
We vary each parameter independently using four matched seeds
and the same 5.57 million agent-step budget
(Fig.~\ref{fig:hyperparam}).

For the horizon length
(Fig.~\ref{fig:hyperparam}(A)),
$H=8$ achieves the highest mean fitness, while $H=4$ performs
slightly worse and $H=16$ substantially degrades performance.
At $H=16$, gradient clipping occurs in 22.56\% of updates,
compared with 0.1\% at $H=8$, suggesting possible
optimization instability at longer horizons.
For morphology sampling
(Fig.~\ref{fig:hyperparam}(B)),
both smaller and larger sampling scales reduce performance
relative to the default $\sigma_0$.
For the morphology learning rate
(Fig.~\ref{fig:hyperparam}(C)),
halving the learning rate substantially reduces performance,
whereas doubling it yields a slightly higher mean fitness,
with greater variability across seeds.

\section{Morphology Parameter-Group Ablations}
\label{app:presence_abaltion}

\begin{figure}[!t]
    \centering
    \includegraphics[width=0.5\textwidth]{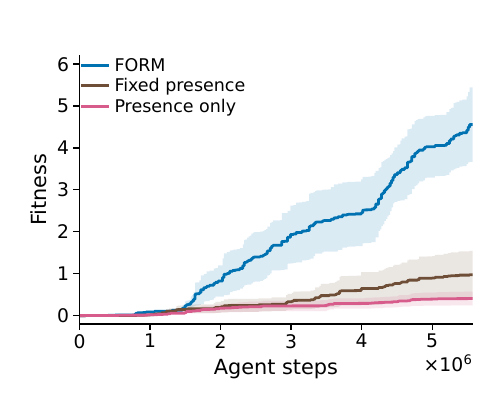}
    \caption{
    \textbf{Morphology parameter-group ablations.}
    \textit{Fixed presence} holds limb presence at its initial
    value while optimizing the remaining morphology parameters,
    whereas \textit{presence only} optimizes presence while
    fixing the remaining morphology parameters.
    Both ablations substantially reduce performance relative
    to full FORM.
    Curves show mean peak fitness across four matched
    seeds, with shading indicating standard errors.
    }
    \label{fig:presence_ablation}
\end{figure}

We examine the contribution of different morphology parameter
groups through two additional ablations.
\textit{Fixed presence} holds limb presence at its initial
value while optimizing the remaining morphology parameters,
whereas \textit{presence only} optimizes presence while
fixing the remaining morphology parameters.
Across four matched seeds, full FORM achieves a mean
peak fitness of 4.55, compared with 0.97 and 0.41
for the two ablations, respectively
(Fig.~\ref{fig:presence_ablation}).
These results highlight the benefit of jointly optimizing
presence and the remaining morphology parameters.

\section{Alternative Candidate Supergraphs}
\label{app:supergraphs}

To explore FORM with different candidate supergraphs,
we consider variations in both the number and arrangement
of appendages.
Beyond the original design that can express up to 6 appendages, we test
supergraphs that can express up to 4 or 8 appendages.
We also consider a hierarchical supergraph in which
each of the six original proximal links can support an
additional two-link branch.
We adapt the morphology representation and corresponding
controller dimensions while retaining the original
co-design procedure and training budget.

\begin{figure}[!htbp]
    \centering
    \includegraphics[width=\textwidth]
    {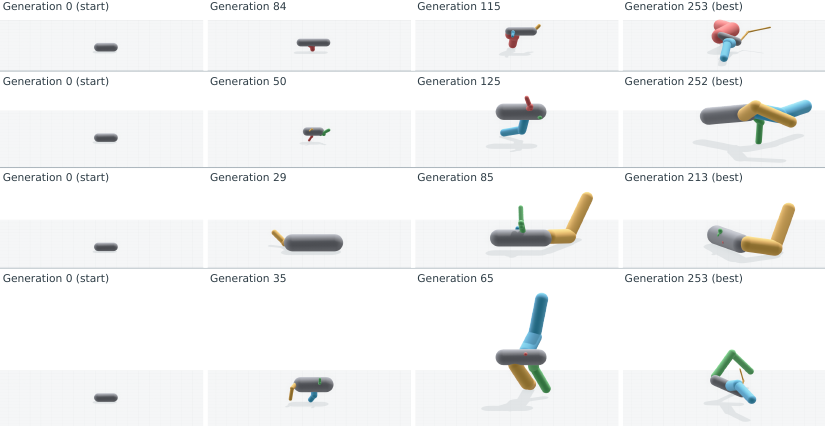}
    \caption{
    \textbf{Four-appendage phylogenies.}
    Four independent evolutionary trials using a
    supergraph with four candidate appendages.
    Each row shows the development from an initially
    sealed capsule (\textit{left}) to a selected design (\textit{right}).
    }
    \label{fig:atlas_4limbs}
\end{figure}

\begin{figure}[!htbp]
    \centering
    \includegraphics[width=\textwidth]
    {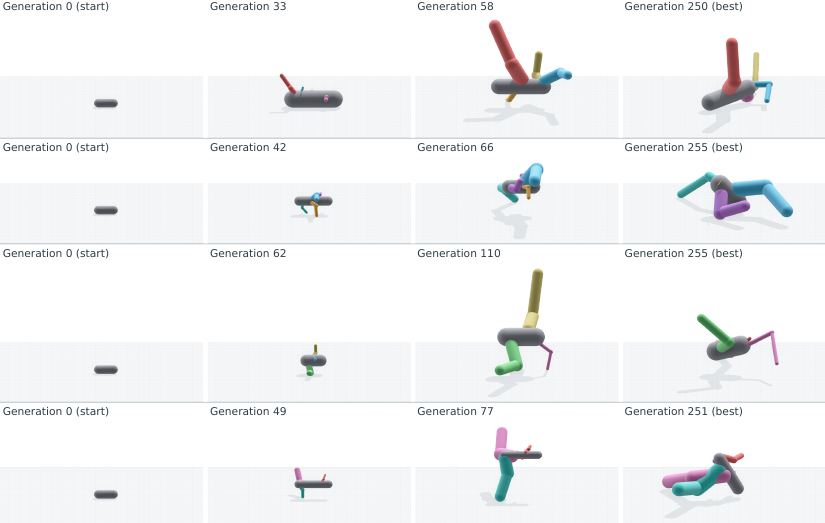}
    \caption{
    \textbf{Eight-appendage phylogenies.}
    Four independent evolutionary trials using a
    supergraph with eight candidate appendages.
    Each row shows the development from an initially
    sealed capsule (\textit{left}) to a selected design (\textit{right}).
    }
    \label{fig:atlas_8limbs}
\end{figure}

\begin{figure}[!htbp]
    \centering
    \includegraphics[width=\textwidth]
    {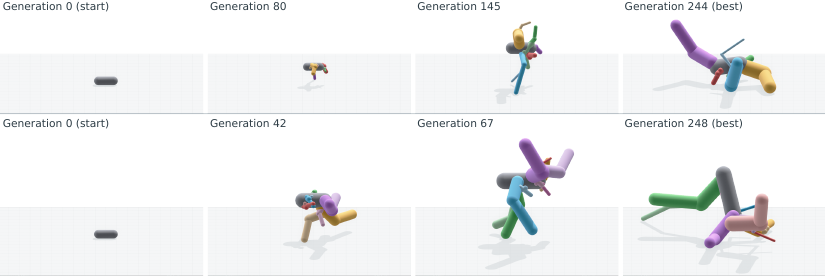}
    \caption{
    \textbf{Appendage-on-appendage phylogenies.}
    Two example evolutionary trials using a hierarchical
    supergraph with additional branches attached to
    existing appendages.
    Each row shows the development from an initially
    sealed capsule (\textit{left}) to a selected design (\textit{right}).
    }
    \label{fig:appendage_on_appendage}
\end{figure}

\begin{figure}[!htbp]
    \centering
    \includegraphics[width=\textwidth]{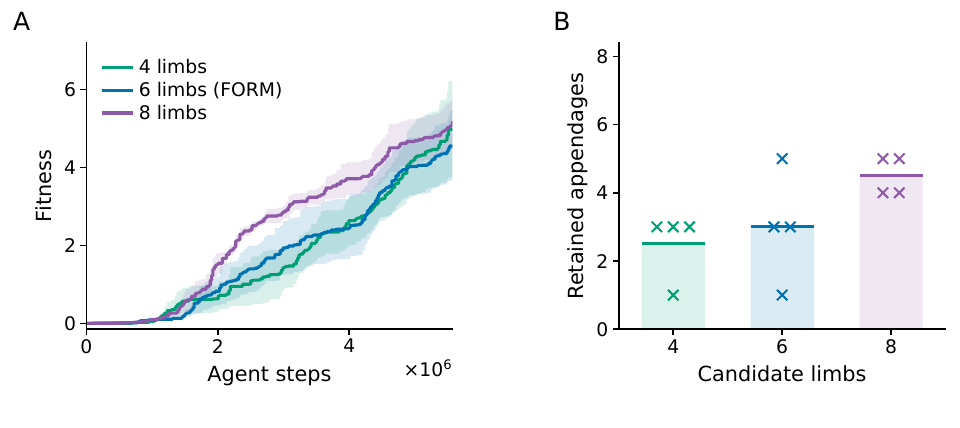}
    \caption{
    \textbf{Sensitivity to candidate appendage count.}
    (A) Mean peak fitness for supergraphs with
    four, six, and eight candidate appendages.
    Curves show means across four common seeds,
    with shading indicating standard errors.
    (B) Numbers of retained appendages in the selected
    best designs after presence-based pruning.
    Points indicate individual runs, and horizontal
    lines indicate group means.
    }
    \label{fig:limbs_468}
\end{figure}

Figure~\ref{fig:limbs_468} compares the four-, six-, and
eight-appendage supergraphs across four common seeds.
Their mean peak fitness values are $4.98$, $4.55$, and $5.15$, respectively, showing no consistent trend with candidate count across the tested configurations.
Despite different supergraph sizes, 10 of the
12 selected designs retain between three and
five appendages after presence-based pruning.
Figures~\ref{fig:atlas_4limbs},
\ref{fig:atlas_8limbs}, and
\ref{fig:appendage_on_appendage}
illustrate the morphological diversity obtained
from these alternative supergraphs.

These experiments demonstrate FORM's flexibility across
different candidate supergraphs. Within each run, the candidate
connectivity remains fixed, while FORM continuously
optimizes appendage presence, geometry, and attachment
locations. This differs from methods such as BodyGen \citep{lu2025bodygen} and Transform2Act \citep{yuan2022transformact}, which explicitly
add or delete limbs within a bounded structural design
space.
FORM instead performs differentiable co-design within a
configurable supergraph, allowing different effective
morphologies to emerge without discrete graph-editing
operations.


\FloatBarrier

\section{Locomotion on Stairs}
\label{app:stairs}

\begin{figure}[!htbp]
    \centering
    \includegraphics[width=\textwidth]{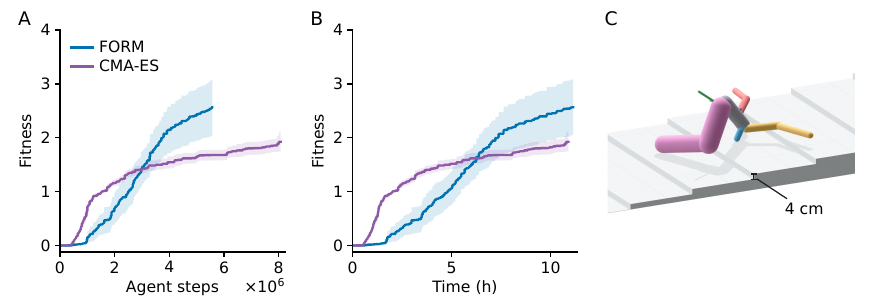}
    \caption{
    \textbf{Locomotion on stairs.}
    We compare FORM and CMA-ES in an environment with
    ascending 4~cm steps.
    Mean peak fitness is plotted against
    (A) agent steps and (B) wall-clock time.
    FORM achieves a higher mean fitness than CMA-ES
    under matched agent-step and wall-clock budgets.
    Curves show the mean across eight matched seeds,
    with shading indicating standard error.
    (C) Visualization of a robot in the staircase environment.
    }
    \label{fig:stairs}
\end{figure}

To explore FORM beyond flat-ground locomotion, we conducted an experiment in an environment with 16 ascending steps,
each 4 cm high (Figure~\ref{fig:stairs}C).
We augment the controller observations with local terrain heights
while retaining the original forward-displacement reward,
morphology-control optimization procedure, and training budget.
Both FORM and CMA-ES are trained in this environment using
matched initializations.

Across eight matched seeds, FORM achieves a higher mean
peak fitness than CMA-ES at the common wall-clock budget of 10.72~h (2.54 vs. 1.89 m;
Figure~\ref{fig:stairs}B).
This advantage is also observed under the matched agent-step
budget (Figure~\ref{fig:stairs}A).

\FloatBarrier

\section{Comparisons with Discrete-Topology Co-design Methods}
\label{app:discrete_topology}

Our comparisons with BodyGen and Transform2Act in Section~\ref{sec:results} adapt these methods to FORM's supergraph, omitting their original discrete
topology-construction stages.
To further evaluate these methods with discrete topology
construction enabled, we introduce additional adaptations
to allow them to explicitly add and remove links under FORM's physical task.

Each episode begins with a root-only capsule.
The design policy performs seven rounds of discrete
topology editing, followed by one round of continuous
attribute adjustment.
The resulting robot then executes a 320-step control
rollout.

We evaluate two topology-construction variants
that directly modify the robot's physical structure:

\begin{itemize}
    \item \textbf{Two-link appendages:}
    Each addition creates a complete two-link appendage
    attached to the root, and each deletion removes an
    entire appendage.
    This variant permits up to six appendages
    (12 movable links), preserving the general
    two-link appendage structure of FORM's original
    candidate supergraph.

    \item \textbf{Single-link tree:}
    Each addition creates one link attached to the root
    or an existing link, while deletions remove leaf
    links.
    The resulting tree supports up to 12 movable links,
    with at most six children of the root, two children
    per non-root link, and a maximum depth of three
    below the root.
    Unlike the two-link method, this allows the
    construction of hierarchical branching structures.
\end{itemize}

Both variants physically instantiate or remove the corresponding bodies, joints, and actuators. In addition, to enable discrete topology construction in FORM's
physical environment, added links are assigned $p=1$.
This also favors the discrete baselines: their
instantiated links have fully enabled geometry and
actuation, whereas FORM's presence is capped at
$p_{\max}=\operatorname{sigm}(3)\approx0.953$.

As described in Section~\ref{sec:exp_setup},
both BodyGen and Transform2Act retain their respective
policy architectures, PPO objectives, and
method-specific credit assignment.
Each method--topology variant is trained for
20.48M control steps across eight seeds. 

\begin{figure}[!t]
    \centering
    \includegraphics[width=0.6\textwidth]{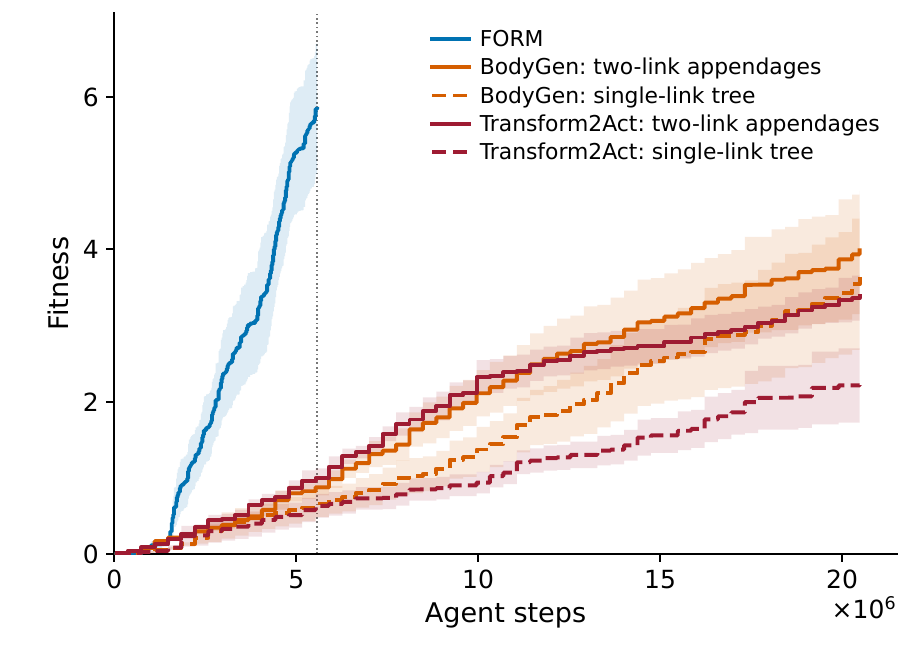}
\caption{
\textbf{Comparisons with Discrete-Topology Co-design Methods.}
We compare FORM with BodyGen and Transform2Act
adapted to our physical environment, with
discrete topology construction enabled.
Solid lines represent two-link appendage construction,
which adds or removes entire root-attached two-link
appendages.
Dashed lines represent single-link tree construction,
which allows individual links to be added to the
root or existing links and removed as leaf nodes.
The vertical dotted line marks FORM's training budget
of 5.57 million agent steps; the discrete baselines
continue to 20.48 million steps.
Curves show mean peak fitness across eight seeds,
with shading indicating standard errors.
}
\label{fig:discrete_topology}
\end{figure}

As shown in Figure~\ref{fig:discrete_topology} and
Table~\ref{tab:discrete_topology_results},
FORM achieves a mean peak fitness of 5.845
within its full training budget of 5.57M steps, compared with 0.634--0.999
for the four discrete variants.
Even after 20.48M steps, the baselines reach
2.219--3.987, remaining below FORM's
5.57M-step performance.

\begin{table}[htbp]
\centering
\caption{
Mean peak forward-displacement fitness
(mean $\pm$ s.e., eight seeds) under FORM's
5.57M-step training budget and the discrete
baselines' full 20.48M-step budget.}

\label{tab:discrete_topology_results}
\small
\begin{tabular}{lcc}
\toprule
Method & 5.57M & 20.48M \\
\midrule
FORM
& $\mathbf{5.845 \pm 0.855}$ & -- \\
BodyGen (two-link)
& $0.876 \pm 0.108$ & $3.987 \pm 0.782$ \\
BodyGen (tree)
& $0.664 \pm 0.179$ & $3.641 \pm 0.851$ \\
Transform2Act (two-link)
& $0.999 \pm 0.127$ & $3.384 \pm 0.298$ \\
Transform2Act (tree)
& $0.634 \pm 0.157$ & $2.219 \pm 0.487$ \\
\bottomrule
\end{tabular}
\end{table}

\FloatBarrier

\section{Training Environment}
\label{app:training_environment}
All training runs were conducted on servers equipped with NVIDIA H100 GPUs. Each run utilized a single GPU. The software environment consisted of Python 3.12, PyTorch 2.11.0, and NVIDIA Warp 1.17.0.dev20260727.

\FloatBarrier

\section{Additional parameters}
\label{app:implementation-settings}

Table~\ref{tab:training} summarizes the  controller and network
settings shared by FORM and CMA-ES. Table~\ref{tab:morph-optim} gives the FORM morphology-optimization
schedule. Tables~\ref{tab:egg53-environment}
and~\ref{tab:actuation_physical_morphology_settings} specify the simulation
and morphology parameters.

\paragraph{Baseline and retraining schedules.}
CMA-ES uses the same 16-episode warmup as FORM, followed by
378 generations to match FORM's wall-clock budget. Each generation
contains 56 candidate environments and 8 center environments.
The initial sampling standard deviations match the FORM
sampling scales in Table~\ref{tab:morph-optim}; subsequent generations
use the covariance adapted by CMA-ES.

BodyGen and Transform2Act both use 64 parallel environments,
each sampling a morphology at the start of every 320-step
episode.
Each PPO iteration collects three episodes per environment
(61,440 control steps) and performs 10 optimization epochs
with minibatches of 2,048.
Both use policy/value learning rates of
$5\times10^{-5}$/$3\times10^{-4}$,
a PPO clipping threshold of $0.2$,
and GAE parameters $\gamma=0.995$ and $\lambda=0.95$.
The initial design distribution matches FORM's
seed-specific initialization, while its mean and
variance are learned thereafter. Both baselines were trained for at least 1,000 parallel episode batches (20.48 million training transitions per seed) to match the wall-clock time of the corresponding FORM run.

The fixed-morphology baselines are trained controller-only for 272 episodes. Fresh-controller retraining fixes the morphology and runs for 256 episodes without a separate warmup. 

\begin{figure}[!ht]
    \centering
    \includegraphics[width=0.5\linewidth]{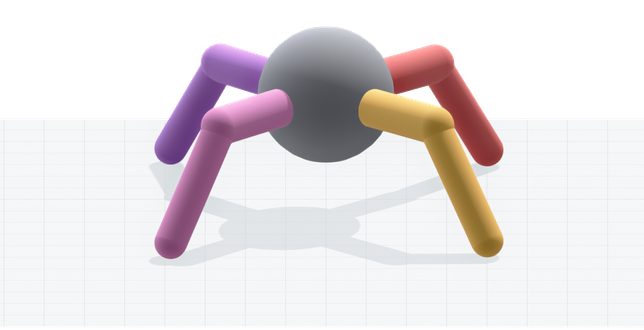}
\caption{\textbf{Fixed Ant-inspired morphology used as a baseline.}
Its morphology is held fixed during controller training; parameters are
given in Table~\ref{tab:actuation_physical_morphology_settings}.}
    \label{fig:ant_baseline}
\end{figure}

\FloatBarrier

\begin{table}[htbp]
\centering
\caption{Controller training and network settings}
\label{tab:training}
\label{tab:networks}
\begin{tabularx}{\linewidth}{@{}
    >{\raggedright\arraybackslash}p{0.52\linewidth}
    >{\raggedright\arraybackslash}X@{}}
\toprule
Parameter & Value \\
\midrule
\multicolumn{2}{@{}l}{\textit{Rollouts and value fitting}} \\
Parallel environments $B$ & $64$ \\
Episode length $T$ / horizon $H$ & $320$ / $8$ control steps \\
Discount $\gamma$ / TD parameter $\lambda$ & $0.9988454$ / $0.95$ \\
Critic minibatch size / batches per pass & $128$ / $4$ \\
Fitting passes per horizon, each critic family & $8$ \\
\midrule
\multicolumn{2}{@{}l}{\textit{Controller optimization}} \\
Actor / critics / temperature optimizer
    & AdamW, $(\beta_1,\beta_2)=(0.7,0.95)$ \\
Actor / critics / temperature learning rates
    & $2\times10^{-3}$ / $5\times10^{-4}$ / $10^{-3}$ \\
AdamW weight decay & $0.01$ \\
Actor learning-rate schedule / bounds
    & KL-adaptive / $[10^{-5},2\times10^{-3}]$ \\
KL reference / adjustment factor & $0.05$ / $1.5$ \\
Actor / critics / temperature gradient-norm limit & $0.5$ \\
Initial entropy temperature $\alpha_0$ & $10^{-3}$ \\
Target entropy $\mathcal H_{\mathrm{target}}$ & $-\dim(\mathcal A)/4$ \\
Morphology target-critic EMA retention & $0.95$ \\
\midrule
\multicolumn{2}{@{}l}{\textit{Policy and value networks}} \\
Actor / critic-member hidden widths & $(128,64,32)$ / $(64,64)$ \\
Ensemble members per critic family & $2$ \\
Hidden-layer normalization / activation & LayerNorm / SiLU \\
Action distribution & Tanh-squashed Gaussian \\
Action log-standard-deviation bounds & $[-5,2]$ \\
\bottomrule
\end{tabularx}
\par\smallskip

\end{table}

\begin{table}[tbp]
\centering
\caption{FORM morphology optimization and population schedule.}
\label{tab:morph-optim}
\begin{tabularx}{\linewidth}{@{}
    >{\raggedright\arraybackslash}p{0.52\linewidth}
    >{\raggedright\arraybackslash}X@{}}
\toprule
Parameter & Value \\
\midrule
Controller warmup with fixed center & $16$ episodes \\
Design-update episodes & $256$: $192$ mixed + $64$ all-center \\
Policy episodes per morphology update $E$ & $1$ \\
Log std., non-presence coordinates & $-1.5$ \\
Log std., presence logits & $\ln(0.5)$ \\
Center allocation in mixed stages
    & Competence-based; fraction in $[0.125,0.75]$ \\
Competence fitness reference / EMA retention & $1.0$ / $0.9$ \\
Design optimizer & Adam, $(\beta_1,\beta_2)=(0,0)$ \\
Morphology learning-rate schedule & Linear, $0.15\to0$ \\
Morphology gradient-norm limit & $5.0$ \\
\bottomrule
\end{tabularx}
\par\smallskip

\end{table}

\begin{table}[tbp]
\centering
\caption{Simulation, contact, and actuation settings.}
\label{tab:egg53-environment}
\begin{tabularx}{\linewidth}{@{}
    >{\raggedright\arraybackslash}p{0.52\linewidth}
    >{\raggedright\arraybackslash}X@{}}
\toprule
Parameter & Value \\
\midrule
\multicolumn{2}{@{}l}{\textit{Integration and contact}} \\
Control interval / physics substeps & $1/60\,\mathrm{s}$ / $32$ \\
Mass-matrix refresh interval & $32$ physics substeps \\
Effective normal stiffness $k_e$ 
    & $3\times10^4\,\mathrm{N\,m^{-1}}$ \\
Normal damping parameter $k_d$ & $500\,\mathrm{N\,s\,m^{-2}}$ \\
Tangential coefficient $k_f$ & $500\,\mathrm{N\,s\,m^{-1}}$ \\
Friction coefficient $\mu_f$ & $1.2$ \\
Contact candidate margin / shape margin & $0.02\,\mathrm{m}$ / $0.003\,\mathrm{m}$ \\
Initial preload penetration bound & $0.005\,\mathrm{m}$ \\
\midrule
\multicolumn{2}{@{}l}{\textit{Actuation and physical properties}} \\
PD frequency / damping ratio & $2\,\mathrm{Hz}$ / $1$ \\
Motor capacity multiplier $c_\tau$ & $4$ \\
No-load speed $\omega_0$ & $20\,\mathrm{rad\,s^{-1}}$ \\
Minimum armature / multiplier
    & $10^{-4}\,\mathrm{kg\,m^2}$ / $1.25$ \\
Passive joint-damping rate & $5\,\mathrm{s^{-1}}$ \\
Joint-limit frequency scale / damping ratio & $150\,\mathrm{s^{-1}}$ / $1$ \\
Hip angle limits & $[-\pi/4,\pi/4]\,\mathrm{rad}$ \\
Relative-knee angle limits & $[-30^\circ,50^\circ]$ \\
Knee rest bend & $55^\circ$ \\
Fixed knee chirality $(\chi_1,\ldots,\chi_6)$ & $(-1,+1,-1,+1,-1,+1)$ \\
Root / appendage density & $(300,250)\,\mathrm{kg\,m^{-3}}$ \\
Proximal length / distal radius ratios & $0.40$ / $0.85$ \\
\bottomrule
\end{tabularx}

\end{table}

\begin{table}[htbp]
\centering
\caption{Morphology initialization, design ranges, and fixed Ant parameters.}
\label{tab:actuation_physical_morphology_settings}
\begin{tabularx}{\linewidth}{@{}
    >{\raggedright\arraybackslash}p{0.25\linewidth}
    >{\raggedright\arraybackslash}p{0.13\linewidth}
    >{\raggedright\arraybackslash}p{0.22\linewidth}
    >{\raggedright\arraybackslash}X@{}}
\toprule
Parameter & FORM initial & FORM range & Ant (fixed) \\
\midrule
Root length $L_c$ (m)
    & $0.14$ & $[0.10,0.45]$ & $0$ \\
Root radius $r_c$ (m)
    & $0.04$ & $[0.035,0.09]$ & $0.17$ \\
Appendage length $L_i$ (m)
    & $0.09$ & $[0.03,0.75]$
    & $(0.557896,\allowbreak 0.18,\allowbreak 0.557896)$ \\
Appendage radius $r_i$ (m)
    & $0.016$ & $[0.013,0.075]$ & $0.0482436$ \\
Surface coordinate $\zeta_i$
    & Randomized & $[0.02,0.98]$
    & $(0.75,\allowbreak 0.50,\allowbreak 0.25)$ \\
Attachment azimuth $\phi_i$ (rad)
    & Randomized & Periodic
    & $(\pm\pi/2,\allowbreak \pm7\pi/30,\allowbreak \pm\pi/2)$ \\
Presence $p_i$
    & $0.12$ & $[0.0474,0.9526]$
    & $(0.95,\allowbreak 0.12,\allowbreak 0.95)$ \\
Meridional tilt $\beta_{m,i}$ (rad)
    & Randomized & $[-\pi/4,\pi/4]$ & $0$ \\
Circumferential tilt $\beta_{c,i}$ (rad)
    & Randomized & $[-\pi/4,\pi/4]$ & $0$ \\
Hip-axis orientation $\eta_i$ (rad)
    & Randomized & $[-\pi/3,\pi/3]$ & $0$ \\
\bottomrule
\end{tabularx}
\par\smallskip
\begin{minipage}{\linewidth}
\raggedright
Triples denote front, middle, and rear appendage pairs; $\pm$ indicates
left/right symmetry. Ant has a spherical root by setting ($L_c=0$).
The presence range is rounded from $[\operatorname{sigm}(-3),\operatorname{sigm}(3)]$.

\end{minipage}
\end{table}

\label{appendix-discussion}

\clearpage
\section*{Generative AI Usage}


We used generative AI tools to assist with  method implementation, editing this paper for readability, and development of plotting and visualization scripts. 

For all other tasks requiring disclosure under the AI Policy for Authors, generative AI was not used. 
We reviewed all AI-assisted contributions for correctness and take responsibility for the final contents of this paper.

\end{document}